\documentclass{article}
\usepackage{arxiv}
\usepackage{times}
\usepackage[T1]{fontenc}
\usepackage{natbib}
\setcitestyle{authoryear,round,citesep={;},aysep={,},yysep={;}}
\usepackage{caption}
\usepackage[hyphens]{url}
\usepackage{amsmath,amssymb}
\usepackage{booktabs}
\usepackage{tabularx}
\usepackage{xcolor}
\usepackage{colortbl}
\definecolor{paperframebg}{RGB}{228,244,236}
\usepackage{multirow}
\usepackage{makecell}
\usepackage{xspace}
\usepackage{graphicx}
\usepackage{tikz}
\usepackage{listings}
\usepackage{newfloat}
\DeclareFloatingEnvironment[name=Listing,placement=tb]{listing}
\usetikzlibrary{arrows.meta,positioning,fit,backgrounds,calc}

\newcommand{\framejudge}{\mbox{FrameJudge}\xspace}

\newcommand{\std}[1]{\,{\scriptsize\textcolor{black!55}{$\pm$#1}}}

\newsavebox{\tblbox}
\newlength{\capw}
\newcommand{\fitcap}{\setlength{\capw}{\wd\tblbox}\ifdim\capw<0.6\linewidth\setlength{\capw}{0.6\linewidth}\fi\ifdim\capw>\linewidth\setlength{\capw}{\linewidth}\fi\captionsetup{width=\capw}}
\usepackage{hyperref}
\hypersetup{colorlinks=true,allcolors=blue}

\title{Paper2Frame: Framework-Conditioned\\Paper-to-Code Generation with Coding Agents}

\renewcommand{\undertitle}{}
\date{}

\author{%
\begin{tabular}{c}
\bf Sungmin Kang\textsuperscript{1,}\thanks{Work done during an internship at Argonne National Laboratory.} \quad
Seok-Ju Hahn\textsuperscript{2} \quad
Zhengzhong Tu\textsuperscript{1} \quad
Kibaek Kim\textsuperscript{2} \\
\\[-0.6em]
\normalfont
\textsuperscript{1}Texas A\&M University \quad
\textsuperscript{2}Argonne National Laboratory \\
\normalfont \texttt{sungmin.kang@tamu.edu}
\end{tabular}
}

\begin{document}
\maketitle
\thispagestyle{fancy}

\begin{abstract}
LLM agents can turn the algorithm from a research paper into working code.
Existing paper-to-code systems generate a separate standalone repository for each algorithm, while researchers collect and run algorithms inside a shared framework for consistent evaluation and maintenance.
Implementing a paper inside such a framework requires reusing the base components that the framework shares across algorithms and placing each algorithm-specific behavior at the extension point where it belongs, without changing the core code of the framework.
We propose Paper2Frame, which implements an algorithm on top of a framework by determining where each element of the algorithm belongs before writing code, using a map of extension points and reusable components that it builds from the framework source.
To evaluate such implementations, we propose \framejudge, which writes grading criteria from the paper and the framework separately and grades run success, algorithm accuracy, and framework faithfulness as three separate measures.
We implement and evaluate 12 papers on three frameworks in federated learning (FL), whose algorithms have a complex structure that spans clients, a server, and communication rounds.
Using three models, 94--100\% of Paper2Frame implementations run successfully, with algorithm scores of 0.92--0.99 and framework scores of 0.83--0.89.
We compare the implementations of Paper2Frame with the official code of seven papers under the same setting, and they reach a final accuracy within 3.1\% of the reference code, which indicates that Paper2Frame implements the algorithms of the papers accurately.
Code is available at \url{https://github.com/APPFL/Paper2Frame}.

\end{abstract}

\section{Introduction}
\label{sec:intro}

\begin{figure*}[!t]
  \centering
  \includegraphics[width=\linewidth]{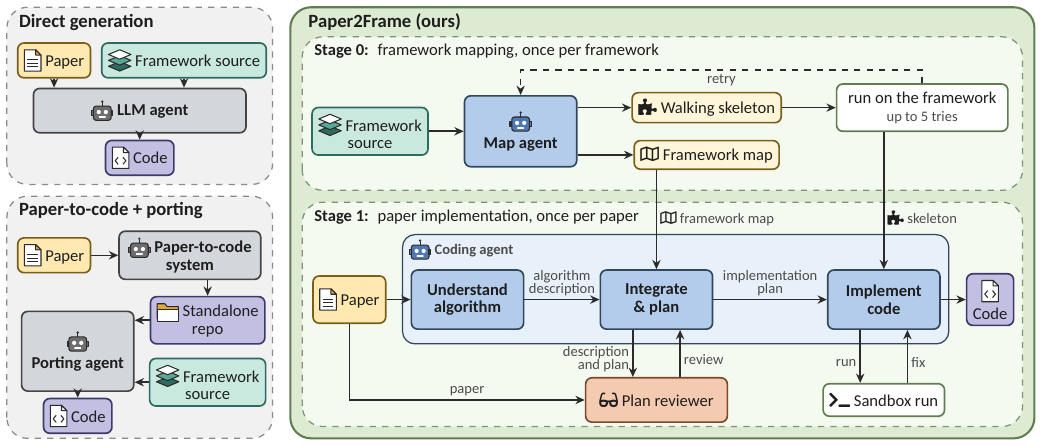}
  \caption{Three routes from a paper to an implementation on a framework.
  Paper2Frame (right) builds a framework map once per framework, reads the paper into an algorithm description, integrates the two into a plan, and implements the code based on the plan.
  In direct generation (top left), a coding agent receives the paper and the framework source and implements the code.
  In paper-to-code + porting (bottom left), a porting agent moves the standalone repository that an existing paper-to-code system generates onto the framework.}
  \label{fig:pipeline}
\end{figure*}

With recent advances in large language models (LLMs), coding agents have shown the ability to implement the algorithm of a research paper.
Building on this ability, recent paper-to-code systems~\citep{seo2026papercode,11462205,zhao-etal-2026-autoreproduce,li2025deepcodeopenagenticcoding,hong-etal-2026-hiras,zhou2025reflectivepapertocodereproductionenabled} have implemented the paper algorithm as a form of standalone repository. 
Each repository has its own file layout, training loop, and data loading, which makes it hard to compare the implementations of different papers under the same setting and to maintain them together.
Researchers instead often collect algorithms in a shared framework, where all methods run on the same base code for training, data handling, and evaluation. 
For a new method to join this practice, its paper therefore has to be implemented directly on top of such a framework.

To implement a paper on top of a framework, a coding agent can be given the paper and the framework source and asked to implement the algorithm directly (\textit{direct generation}), or a paper-to-code system can generate a standalone repository that an agent then ports onto the framework (\textit{porting}). 
Direct generation reads the algorithm, learns the framework, and decides where each part of the algorithm belongs all at once while writing the code, and porting infers it from a repository whose structure was fixed before the framework was given.
Neither route has an explicit step for this decision (Figure~\ref{fig:dag}), so the agent decides where each part should be implemented on the fly, piece by piece as it writes or ports the code, without first laying out where the whole algorithm fits in the framework.
As a result, the code can skip the components that the framework already provides, run the algorithm with a runner of its own that bypasses the runner of the framework, or edit the core code of the framework.

We propose Paper2Frame, which decomposes the algorithm of a paper into separate operations and states, determines where each of them belongs in the framework and which existing components it should reuse, and implements each part at its assigned location.
Once per framework, a map agent reads the framework source into a \textit{framework map} that records the extension points, reusable components, and how the runner drives execution.
For each paper, a coding agent reads the paper alone into an \textit{algorithm description} which outlines the key operations and states of the algorithm, combines the description with the map into a \textit{plan} that assigns every operation and state to a location in the framework, and implements the plan into a code on top of the framework. 
The map agent also builds a \textit{walking skeleton}, the smallest program that runs end to end on the framework, to confirm what the map records, and an independent reviewer agent checks the plan against the paper. 
Since the paper and the framework are read in separate contexts, each reading concentrates on one source without losing its details, and the description and the map are then integrated into a plan, so that the algorithm can be placed correctly even in a complex framework where it spreads over many locations.

To grade such implementations, we propose \framejudge, which scores whether the code runs, how accurately it implements the algorithm, and how faithfully it builds on the framework, each as a separate measure.
A \textit{criteria model} writes an \textit{algorithm checklist} that covers each operation of the algorithm from the paper alone, \textit{framework-integrity criteria} for each framework from its source alone, and an \textit{algorithm--framework rubric} that integrates the two for each pair of paper and framework.
A separate grading model then checks the generated code and its execution trace against these criteria, giving a binary run success and an algorithm score and a framework score between 0 and 1.
In our validation, \framejudge detects 29 of 30 defects planted in correct implementations and gives the same verdict on 94--98\% of the items when the same code is graded twice.

We study this problem in federated learning (FL), where one algorithm spreads its computation and state over client training, server aggregation, and the communication between them in every round~\citep{pmlr-v54-mcmahan17a}, so deciding where each part belongs is central to implementing it.
We survey FL papers at major machine learning venues from 2019 to 2025 and find that, out of 861 papers, only 408 released code and only 37 of these build on an actively maintained FL framework (Figure~\ref{fig:motivation} in Appendix~\ref{app:motivation}).
This motivates paper-to-code systems that implement a paper directly on top of an existing framework.
We use three actively maintained FL frameworks, APPFL~\citep{ryu2022appfl}, Flower~\citep{beutel2020flower}, and NVIDIA FLARE~\citep{roth2022nvidia}.

We evaluate Paper2Frame on 12 papers from several areas of FL,
using three coding models, against direct generation and three published paper-to-code systems~\citep{seo2026papercode,li2025deepcodeopenagenticcoding,zhao-etal-2026-autoreproduce} followed by porting, and \framejudge grades all implementations blind.
Across the three coding models, 94--100\% of the implementations of Paper2Frame run successfully, with algorithm scores of 0.92--0.99 and framework scores of 0.83--0.89, while direct generation reaches framework scores of 0.24--0.75, and many implementations of the baselines even edit the core code of the framework or do not use the framework at all.
We compare the implementations of Paper2Frame with the official code of seven papers under the same setting, where they differ from the official code by only up to 3.1\% in final accuracy, closely reproducing the original methods.

We summarize our main contributions as follows:
\begin{itemize}
  \item We propose Paper2Frame, an agentic system that implements a paper algorithm directly inside a framework, placing each part of the algorithm where it belongs in the framework through an explicit plan of this placement.
  \item We provide \framejudge, an evaluation system for code that implements an algorithm on top of a framework, which grades whether the code runs, how accurately it implements the algorithm, and how faithfully it builds on the framework.
  \item Through experiments on 12 FL papers, three frameworks, and three coding models, we show that Paper2Frame outperforms existing approaches and produces accurate implementations that match the final accuracy of the official code within only 3.1\%.
\end{itemize}

\section{Related Work}
\label{sec:related}

\noindent\textbf{Paper-to-code agents.}\quad
Existing paper-to-code systems implement the algorithm of a paper as a standalone code repository.
Paper2Code~\citep{seo2026papercode} plans the repository, analyzes each file, and writes the files in dependency order, and HiRAS~\citep{hong-etal-2026-hiras} extends these phases with manager agents and an execution agent.
DeepCode~\citep{li2025deepcodeopenagenticcoding} distills the paper into an implementation blueprint and writes the code with a memory of the written files and retrieval of related repositories, and AutoReproduce~\citep{zhao-etal-2026-autoreproduce} retrieves the code of the papers that the target paper cites and repairs its experiment code from execution errors.
AutoP2C~\citep{11462205} also parses the figures and equations of the paper, and RePro~\citep{zhou2025reflectivepapertocodereproductionenabled} revises the code against fine-grained criteria extracted from the paper.
Each of these systems designs its own files, training loop, and data loading, so its output runs on its own and is not built to enter a framework that researchers already use.

\noindent\textbf{Code generation in existing code bases.}\quad
Several lines of work generate code that has to fit into an existing code base.
Repository-level methods retrieve related code from the repository iteratively~\citep{zhang-etal-2023-repocoder} or retrieve the documentation of a library~\citep{zan-etal-2022-language,zhou2023docprompting}, and coding agents navigate and edit the repository with tools~\citep{zhang-etal-2024-codeagent,NEURIPS2024_5a7c9475,wang2025openhands}, where an issue or an instruction names the place to change.
Research-code benchmarks ask the agent to implement a target function or fill in masked code inside the repository of the authors~\citep{xiang2025scireplicatebench,yan-etal-2025-lmr,NEURIPS2025_cd0d0a87}, and ResearchCodeAgent~\citep{gandhi2024researchcodeagent} implements a method by editing a starter script that comes with the task, so the task itself gives the place of the new code.
The PHM reproduction system~\citep{theiler2026paperbenchmarkagenticframeworkbased} implements prognostics and health management (PHM) papers inside an existing benchmarking framework of that field by mapping each paper onto the predefined typed slots of the framework.
Paper2Frame reads the source of each framework and plans where each part of the algorithm is implemented in the framework before writing any code.
We discuss related work in Appendix~\ref{app:related} in more detail.

\section{Paper2Frame}
\label{sec:method}

\subsection{Problem Formulation}
\label{sec:method:task}

\noindent\textbf{Notations.}\quad
A paper $P$ describes an algorithm $A$, which consists of a set of operations $O$, the computations it performs at each step, and a set of state variables $S$, the values it keeps across steps.
A framework $F$ is an existing code base with extension points $E(F)$, such as base classes, hooks, and configuration keys, reusable components $R(F)$ that implement common steps, and a runner, the part of $F$ that drives execution and calls the components at each step.
We write $p$ as the output distribution of a coding agent, with a fixed model and instructions for each step.
Paper-to-code generation usually produces a standalone implementation $C_0 \sim p(C_0 \mid P)$, and we study framework-conditioned paper implementation $C \sim p(C \mid P, F)$, where $C$ is the code that a paper-to-code system generates and adds to $F$.
$C$ solves the task when $F$ with $C$ computes $A$ as the paper defines it, and every element of $O \cup S$ enters $F$ through $E(F)$ under the runner of $F$, with the files of $F$ unchanged and $R(F)$ reused wherever it already provides the required behavior.
The central decision is therefore a placement $\pi: O \cup S \rightarrow E(F)$ that assigns each operation and each state variable to the extension point that implements it.
Placement $\pi$ has to be inferred from both $P$ and $F$. 

\begin{figure}[t]
  \centering
  \includegraphics[width=0.5\linewidth]{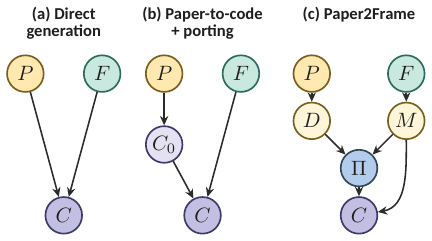}
  \caption{Information flow in the three framework-conditioned paper-to-code systems.
  Each edge points from an input to the output that a step produces from it.}
  \label{fig:dag}
\end{figure}

\subsection{Workflow}
\label{sec:method:workflow}

We introduce Paper2Frame, which implements a paper inside a framework in two stages, as Figure~\ref{fig:pipeline} shows.
Once per framework, a map agent reads the framework source and writes a framework map $M$ together with a walking skeleton.
For each paper, a coding agent reads the paper and writes an algorithm description $D$, integrates the description with the map into a plan $\Pi$ that a reviewer agent checks, and implements the plan as the code $C$ starting from the skeleton.

\noindent\textbf{I. Mapping the framework.}\quad
A map agent reads the source of the framework and writes a \textit{framework map} $M$ that records the extension points $E(F)$, the reusable components $R(F)$, and how the runner drives execution, citing a file and line range for every fact.
The map also records the data paths that an algorithm may use, such as an extra value sent with the model, state that a client keeps across rounds, and the participants of each round.
The map agent also writes a \textit{walking skeleton}, a small program that runs end to end on the framework, to confirm the structure of the framework and to provide a working base setup for code implementation.
In our skeleton, the runner of the framework executes FedAvg with a small model and synthetic data through example components built from the reusable components of the framework, and it sends a value along each data path in the map and prints what the receiving side holds, so every recorded path is confirmed by a run.
The map and the skeleton are built once per framework and reused for every paper, where the map tells the coding agent where each part can go, and the skeleton shows how components plug into the runner and serves as the starting point of the implementation.

\begin{figure}[!t]
  \centering
  \includegraphics[width=0.65\linewidth]{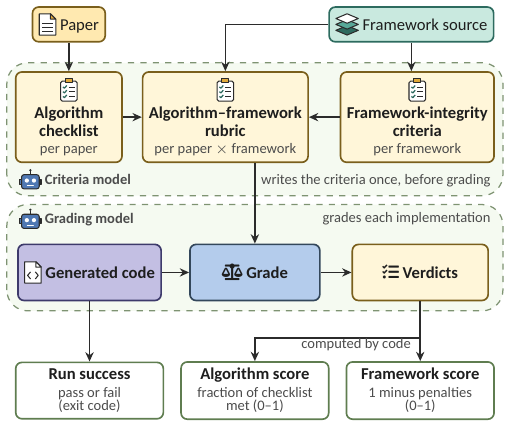}
  \caption{Overview of \framejudge.
  A criteria model writes the grading criteria from the paper and the framework source.
  A grading model grades the generated code and its execution trace against these criteria, and a scoring script computes the three scores from its verdicts, the trace, and the exit status of the run.}
  \label{fig:judge}
\end{figure}

\noindent\textbf{II. Understanding the algorithm.}\quad
The coding agent reads the paper and writes an \textit{algorithm description} $D$ that lists the operations $O$ and the state $S$ of the algorithm, states the order of the operations, what each computes, and when each value is taken, and names the values that the running code should print to show that it behaves as the paper defines.
The description serves as the reference of the algorithm in the later steps, which work from the description and compare to the paper only when a reviewer agent disagrees with it.

\noindent\textbf{III. Placing the algorithm on the framework.}\quad
The agent then integrates the description with the map into a \textit{plan} $\Pi$ that determines where in the framework each part of the algorithm is implemented, that is, the placement $\pi$.
For every operation and state, the plan names the location in the framework that implements it and states whether the framework already provides it, whether it extends a hook of the framework, or whether it needs new code at an extension point.
To verify the plan, an independent reviewer agent first reads the paper and forms its own understanding of the algorithm, and then compares this understanding with the description, the plan, the framework source, the map, and the skeleton.
When it finds a mismatch, the reviewer agent reports the problem with evidence from the paper, the plan, and the framework source, such as a misread step, a default behavior of the framework that silently replaces part of the algorithm, or a component written anew where the framework already provides it.
The coding agent checks each reported problem against the paper and revises the description or the plan where the problem is confirmed.

\begin{table}[!t]
\centering
\footnotesize
\renewcommand{\arraystretch}{1.25}
\setlength{\tabcolsep}{5pt}
\begin{lrbox}{\tblbox}\begin{tabular}{@{}l l@{}}
\toprule
\textbf{Test} & \textbf{Result} \\
\midrule
Planted defects detected & 29 / 30 (97\%) \\
\addlinespace[3pt]
\multirow{2}{*}{Same verdict on regrading} & Algorithm: 147 / 150 (98\%) \\
 & Framework: 145 / 154 (94\%) \\
\addlinespace[3pt]
\makecell[l]{Comparison with reference code\\under the same setting} & \makecell[l]{7 / 7 papers within 3.1\%\\of final accuracy} \\
\bottomrule
\end{tabular}\end{lrbox}\usebox{\tblbox}
\fitcap
\caption{Reliability tests of \framejudge.}
\label{tab:judge}
\end{table}

\begin{table*}[!t]
\centering
\footnotesize
\setlength{\tabcolsep}{4pt}
\begin{tabular}{l|ccccc|cc|cc|cc}
\toprule
 & \multicolumn{5}{c|}{\textbf{All frameworks}} & \multicolumn{2}{c|}{\textbf{APPFL}} & \multicolumn{2}{c|}{\textbf{NVIDIA FLARE}} & \multicolumn{2}{c}{\textbf{Flower}} \\
\textbf{System} & \makecell{Run\\(\%)} & \makecell{Algo-\\rithm} & \makecell{Algorithm\\1.0 (\%)} & \makecell{Frame-\\work} & \makecell{Frame-\\work 0 (\%)} & \makecell{Run\\(\%)} & \makecell{Frame-\\work} & \makecell{Run\\(\%)} & \makecell{Frame-\\work} & \makecell{Run\\(\%)} & \makecell{Frame-\\work} \\
\midrule
\multicolumn{12}{l}{\textit{gpt-oss-120b}} \\
Direct & 78 & 0.78 & 33 & 0.47 & 36 & 83 & 0.42 & 58 & 0.20 & \textbf{92} & 0.80 \\
Paper2Code + porting & 44 & 0.70 & 22 & 0.53 & 28 & 58 & 0.35 & 50 & 0.50 & 25 & 0.75 \\
DeepCode + porting & 45 & 0.73 & 24 & 0.44 & 36 & 45 & 0.31 & 45 & 0.37 & 45 & 0.66 \\
AutoReproduce + porting & 64 & 0.82 & 28 & 0.62 & 19 & \textbf{92} & 0.34 & 25 & \textbf{0.81} & 75 & 0.71 \\
\rowcolor{paperframebg}Paper2Frame & \textbf{94} & \textbf{0.92} & \textbf{42} & \textbf{0.83} & \textbf{3} & \textbf{92} & \textbf{0.86} & \textbf{100} & 0.77 & \textbf{92} & \textbf{0.87} \\
\midrule
\multicolumn{12}{l}{\textit{GPT-5.6 Luna}} \\
Direct & 94 & 0.85 & 31 & 0.24 & 64 & \textbf{100} & 0.07 & 92 & 0.08 & 92 & 0.58 \\
Paper2Code + porting & 89 & 0.89 & 78 & 0.01 & 97 & 83 & 0.02 & 92 & 0.00 & 92 & 0.00 \\
DeepCode + porting & 97 & 0.95 & 56 & 0.01 & 97 & 92 & 0.02 & \textbf{100} & 0.00 & \textbf{100} & 0.00 \\
AutoReproduce + porting & \textbf{100} & 0.90 & 64 & 0.01 & 94 & \textbf{100} & 0.02 & \textbf{100} & 0.00 & \textbf{100} & 0.02 \\
\rowcolor{paperframebg}Paper2Frame & \textbf{100} & \textbf{0.98} & \textbf{81} & \textbf{0.88} & \textbf{0} & \textbf{100} & \textbf{0.89} & \textbf{100} & \textbf{0.81} & \textbf{100} & \textbf{0.92} \\
\midrule
\multicolumn{12}{l}{\textit{Claude Sonnet 5}} \\
Direct & 79 & 0.87 & 75 & 0.75 & 12 & 88 & 0.73 & 50 & 0.58 & \textbf{100} & \textbf{0.94} \\
\rowcolor{paperframebg}Paper2Frame & \textbf{100} & \textbf{0.99} & \textbf{88} & \textbf{0.89} & \textbf{0} & \textbf{100} & \textbf{0.92} & \textbf{100} & \textbf{0.85} & \textbf{100} & 0.89 \\
\bottomrule
\end{tabular}
\caption{Run success, algorithm accuracy, and framework faithfulness of each system over 12 papers and three frameworks, with 8 papers for Claude Sonnet 5.
Algorithm 1.0 is the share of implementations with fully correct algorithm behavior, and Framework 0 the share that leave the framework unused, run the algorithm with their own runner, or damage its core code.}
\label{tab:quality}
\end{table*}

\noindent\textbf{IV. Implementing the plan.}\quad
The agent implements the plan as the code $C$ on a copy of the skeleton, keeping its runner and replacing its example components with the components that the plan names, so the code runs under the runner of the framework.
It runs the code in a sandbox, compares the printed values with the description, and fixes the code until it runs as the description defines.
Appendix~\ref{app:fl} gives the details of the workflow for FL.

\subsection{Context Isolation and Explicit Grounding}
\label{sec:method:design}

Figure~\ref{fig:dag} draws the three routes under this formulation as graphs.
Direct generation draws $C \sim p(C \mid P, F)$ in a unified process, so reading the algorithm, learning the framework, and deciding $\pi$ all happen implicitly while the code is written.
Paper-to-code + porting draws $C_0 \sim p(C_0 \mid P)$ and then $C \sim p(C \mid C_0, F)$, where the structure of $C_0$ is fixed before $F$ is seen, and the porting step infers $\pi$ from $C_0$ without the paper.
In contrast, Paper2Frame builds $D$ and $M$ in separate contexts and combines them with $P$ and $F$ into $\Pi$.
Since the model and the instructions of each step are fixed and each step runs separately, the generation factorizes as
\begin{equation}
p(D, M, \Pi, C \mid P, F) = \underbrace{p(D \mid P)\, p(M \mid F)}_{\text{context isolation}} \cdot \underbrace{p(\Pi \mid D, M, P, F)}_{\text{explicit grounding}}\; \underbrace{p(C \mid \Pi, D, M, P, F)}_{\text{implementation}}.
\label{eq:factor}
\end{equation}
In this factorization, $D \perp F \mid P$ and $M \perp P \mid F$, as the algorithm description comes from the paper alone and the framework map from the framework alone, and $\pi$ is decided in $p(\Pi \mid D, M, P, F)$ as a separate step with all of them in view.
Reading the paper alone keeps the understanding of the algorithm free from the defaults of the framework, which can replace part of the algorithm when both are read at once, and $D$ fixes what the algorithm computes while leaving the structure of the code to the plan.
Likewise, reading the framework alone lets one map, checked once by running its skeleton, serve every paper on that framework.
Finally, deciding $\pi$ explicitly in $\Pi$ makes it possible to check that every operation and state has a location in the framework and that each location runs under the runner of the framework.
Paper2Frame thus decomposes framework-conditioned paper implementation into smaller problems, each checked against the paper, an early run of the skeleton on the framework, or the earlier outputs, and corrected through the review and the runs in the sandbox.

\section{\framejudge}
\label{sec:eval}
\label{sec:setup:metrics}

\framejudge grades generated code against a \textit{judge map} of grading criteria built from the paper and the framework, as Figure~\ref{fig:judge} shows, and reports run success, \textit{algorithm accuracy}, and \textit{framework faithfulness} as three separate measures.

\subsection{Judge Map}
\label{sec:eval:judge}
A criteria model builds each part of the judge map under fixed prompts, the algorithm checklist from the paper, the framework-integrity criteria from the framework source, and the algorithm--framework rubric from the checklist and the framework source.
The algorithm checklist of each paper states how the algorithm behaves, from initialization and local training to aggregation, the state kept across rounds, and boundary cases such as the first round.
On the framework side, the framework-integrity criteria of each framework describe the behavior that every user of the framework relies on.
Bringing the two together, the algorithm--framework rubric of each pair names the extension points that can hold each change, the framework features to reuse, and where each kept value belongs.
Each part depends only on the paper, the framework, or the pair, so adding a paper or a framework builds only the new parts, as Appendix~\ref{app:judge} describes.

\subsection{Grading}
\label{sec:eval:grading}
Using the judge map, a grading model grades the implemented code on the framework.
We first run the entry script of the generated code once with a tracer, which records whether the framework or the generated code drives the rounds and thus shows whether the code really runs on the framework.
The grading model receives the generated code together with the output and the trace of this run, with the names that reveal the system or the model removed, and gives a verdict on each item of the judge map, citing the file and lines of the code that support it.
A scoring script then computes the three scores from the verdicts, the trace, and the exit status of the run with fixed rules.

\noindent\textbf{Run success.}\quad
Run success grades the generated code as a binary pass or fail, which passes when the entry script finishes without error within a time limit, and we report the share that passes.

\noindent\textbf{Algorithm accuracy.}\quad
Algorithm accuracy measures how accurately the code computes the algorithm as the paper defines it, and the judge marks each checklist item as \textit{correct}, \textit{partial}, \textit{wrong}, or \textit{missing} according to what the code does during training.
The algorithm score counts a correct item as 1 and a partial one as 0.5 over the required items, which gives a value between 0 and 1, and we also report the share of implementations with the full score.

\noindent\textbf{Framework faithfulness.}\quad
Framework faithfulness measures how faithfully the code is built on the framework as the rubric describes, starting from 1 and losing 0.2 for each issue against the rubric and up to 0.4 for rewritten framework features, with caps for code that drives framework components with its own runner and for changes outside the framework.
The score is 0 when the code uses no framework, drives execution with its own runner and communication, or breaks behavior that other users of the framework rely on, and we also report the share of implementations with a score of 0, with the full rules in Appendix~\ref{app:judge}.

\begin{figure*}[!t]
\centering
\includegraphics[width=\textwidth]{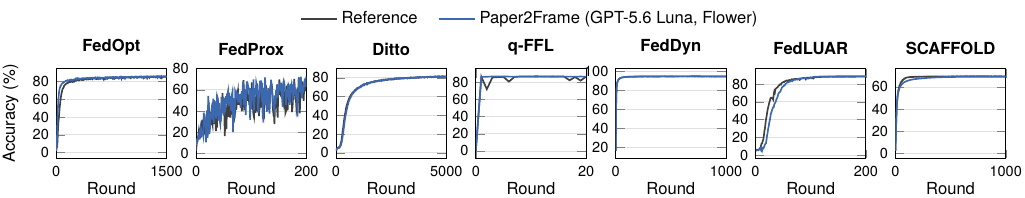}
\caption{Test accuracy curves of the reference code and the Paper2Frame implementation.
Overlapping curves mean that the Paper2Frame implementation learning trends align with the reference.}
\label{fig:reference_curves}
\end{figure*}

\subsection{Judge Reliability}
\label{sec:eval:reliability}
Since \framejudge builds its criteria and verdicts with language models, we test their reliability, as Table~\ref{tab:judge} summarizes and Appendix~\ref{app:judge_validation} details.
First, we plant one defect per copy in nine implementations that the judge graded as correct, with seven kinds of defects in the algorithm and three in the use of the framework, of which the judge detects 29 of the 30.
The one missed defect replaces random client selection with a fixed choice, which the checklist leaves to the experimental setting.
Second, grading the same nine implementations again to check consistency keeps 98\% of the algorithm verdicts and 94\% of the framework verdicts.
Third, the seven implementations with the full algorithm score train within 3.1\% of the official reference code under the same setting (Section~\ref{sec:results:reference}).

\section{Experimental Setup}
\label{sec:setup}

\subsection{Papers and Frameworks}
\label{sec:setup:tasks}

\noindent\textbf{Papers.}\quad
FL research spans many areas, such as optimization, client drift under heterogeneous data, personalization, communication efficiency, and fairness, and we draw our papers from all of these areas.
The papers also differ in where they change a server and client framework, from client training alone to server aggregation and the state kept on each side.
We select 12 papers, FedOpt~\citep{reddi2021adaptive}, FedSPS~\citep{mukherjee2024locallyadaptivefederatedlearning}, and FedAvg-M~\citep{cheng2024momentum} for optimization, FedProx~\citep{MLSYS2020_1f5fe839}, SCAFFOLD~\citep{pmlr-v119-karimireddy20a}, FedDyn~\citep{acar2021federated}, and FedCDA~\citep{wang2024fedcda} for client drift and heterogeneity, Ditto~\citep{pmlr-v139-li21h} and AdaPeD~\citep{ozkara2023a} for personalization, FedPAQ~\citep{pmlr-v108-reisizadeh20a} and FedLUAR~\citep{NEURIPS2025_7ccae68f} for communication efficiency, and q-FFL~\citep{Li2020Fair} for fairness.
Each paper is converted from its PDF into Markdown with its figures by MinerU~\citep{wang2026mineru2} and given as input in this form.

\noindent\textbf{Frameworks.}\quad
FL has been studied actively and has several well-maintained frameworks, and we use APPFL v1.11.0~\citep{ryu2022appfl}, NVIDIA FLARE 2.9.0~\citep{roth2022nvidia}, and Flower 1.39.0~\citep{beutel2020flower}.
Before the experiments, we remove from each framework the shipped implementations of the algorithms under study and the code that only serves deployment and operation, and keep everything an algorithm builds on.
We provide the details of this preprocessing in Appendix~\ref{app:frameworks}.

\subsection{Models}
\label{sec:setup:models}

We use three coding models, gpt-oss-120b, GPT-5.6 Luna, and Claude Sonnet 5, each with high reasoning effort.
Paper2Frame and direct generation run with all three, Claude Sonnet 5 on 8 of the 12 papers (Ditto, FedCDA, FedDyn, FedLUAR, FedOpt, FedPAQ, FedProx, and SCAFFOLD), and paper-to-code + porting runs with gpt-oss-120b and GPT-5.6 Luna, with the same model in both stages.
The map agent of Paper2Frame uses Claude Sonnet 5 for every coding model.
For \framejudge, Claude Sonnet 5.5 at high effort builds the judge map and Claude Haiku 5.5 at high effort grades the generated code.

\begin{table}[!t]
\centering
\footnotesize
\setlength{\tabcolsep}{2.5pt}
\begin{lrbox}{\tblbox}\begin{tabular}{lccccc}
\toprule
& \multicolumn{2}{c}{\textbf{Reference}} & \multicolumn{2}{c}{\textbf{Generated}} & \\
\cmidrule(lr){2-3}\cmidrule(lr){4-5}
\textbf{Paper} & \textbf{Final} & \textbf{Best} & \textbf{Final} & \textbf{Best} & \textbf{Diff. (\%)} \\
\midrule
FedOpt & 85.3\std{0.2} & 86.1\std{0.1} & 85.8\std{0.3} & 86.3\std{0.0} & 0.6 \\
FedProx & 61.9\std{0.5} & 71.6\std{0.5} & 63.8\std{0.4} & 73.1\std{0.4} & 3.1 \\
Ditto & 81.2\std{0.3} & 81.8\std{0.4} & 81.3\std{0.1} & 82.0\std{0.2} & 0.1 \\
q-FFL & 86.0\std{0.4} & 87.4\std{0.7} & 86.8\std{0.5} & 87.1\std{0.6} & 0.9 \\
FedDyn & 94.5\std{0.3} & 94.9\std{0.1} & 94.7\std{0.2} & 94.8\std{0.1} & 0.1 \\
FedLUAR & 88.3\std{1.7} & 88.5\std{1.7} & 88.7\std{0.3} & 88.8\std{0.2} & 0.4 \\
SCAFFOLD & 69.6\std{0.0} & 69.8\std{0.0} & 69.3\std{0.0} & 69.3\std{0.0} & 0.4 \\
\bottomrule
\end{tabular}\end{lrbox}\usebox{\tblbox}
\fitcap
\caption{Test accuracy (\%) of the reference code and the Paper2Frame implementation under the same setting.
Diff.\ is the relative difference in final accuracy (\%).}
\label{tab:reference}
\end{table}

\subsection{Paper-to-Code Baselines}
\label{sec:setup:systems}

We compare Paper2Frame with two natural baselines for framework-conditioned paper implementation, shown in Figure~\ref{fig:pipeline}.
The first, \textit{direct generation}, gives one agent the paper, the framework checkout, and the same task statement and tools as Paper2Frame, and lets it write the code in one stage.
The second, \textit{paper-to-code + porting}, first generates a standalone repository from the paper with an existing paper-to-code system and then has a porting agent move the repository onto the framework.
The porting agent receives only the code files of the repository and the framework checkout, and is told to keep the algorithm exactly as the code computes it and to move it onto the extension points and the runner of the framework.
As the paper-to-code system, we use Paper2Code~\citep{seo2026papercode}, DeepCode~\citep{li2025deepcodeopenagenticcoding}, or AutoReproduce~\citep{zhao-etal-2026-autoreproduce}.
We grade only the ported code, since the standalone repositories do not target a framework.

\begin{table}[!t]
\centering
\footnotesize
\setlength{\tabcolsep}{4pt}
\begin{lrbox}{\tblbox}\begin{tabular}{lcccc}
\toprule
\textbf{Method} & \makecell{\textbf{Algorithm}\\\textbf{accuracy}} & \makecell{\textbf{Framework}\\\textbf{faithfulness}} & \makecell{\textbf{Acc.}\\$\alpha{=}0.1$} & \makecell{\textbf{Acc.}\\$\alpha{=}0.5$} \\
\midrule
FedAvg & -- & -- & 59.0\std{0.7} & 66.2\std{0.6} \\
FedProx & 1.00 & 0.92 & 62.4\std{0.2} & 66.3\std{0.9} \\
SCAFFOLD & 1.00 & 0.84 & 66.8\std{0.3} & 69.5\std{0.6} \\
FedDyn & 1.00 & 0.93 & 65.7\std{0.7} & 68.5\std{0.6} \\
FedOpt & 1.00 & 0.87 & 61.4\std{0.6} & 66.3\std{0.6} \\
FedNova & 1.00 & 1.00 & 56.1\std{1.7} & 66.1\std{0.5} \\
MOON & 1.00 & 0.87 & 58.8\std{3.0} & 64.7\std{0.4} \\
FedExP & 1.00 & 0.93 & 62.2\std{0.6} & 67.4\std{0.2} \\
\bottomrule
\end{tabular}\end{lrbox}\usebox{\tblbox}
\fitcap
\caption{Judge scores and final test accuracy (\%) of the non-IID algorithms on Flower with CIFAR-10 under Dirichlet label skew $\alpha$.
FedAvg uses the basic implementation of Flower.}
\label{tab:noniid}
\end{table}

\section{Experimental Results}
\label{sec:results}

\subsection{Main Results}
\label{sec:results:quality}

Table~\ref{tab:quality} shows that Paper2Frame reaches the highest value or ties on every measure with every coding model, with run success of 94 to 100\%, algorithm accuracy of 0.92 to 0.99, and framework faithfulness of 0.83 to 0.89, and only one of its 96 implementations scores 0 in framework faithfulness.
The baselines lose most in framework faithfulness, 0.24 to 0.75 for direct generation and 0.01 to 0.62 for paper-to-code + porting, even when they compute the algorithm accurately, as paper-to-code + porting with GPT-5.6 Luna does at 0.89 to 0.95 in algorithm accuracy.
The gap is large on APPFL and NVIDIA FLARE and smallest on Flower, where direct generation with Claude Sonnet 5 exceeds Paper2Frame in framework faithfulness, 0.94 against 0.89.

\noindent\textbf{Analysis.}\quad
With GPT-5.6 Luna, 101 of the 105 implementations of paper-to-code + porting score 0 in framework faithfulness, and in 94 of them the generated code drives execution with a runner of its own in place of the runner of the framework, or the framework never runs.
The porting step tends to keep the runner of the standalone repository, since the structure of the repository is fixed before the framework is seen, as Section~\ref{sec:method:design} discusses.
Direct generation scores 0 in framework faithfulness in 39 of its 96 implementations, 15 with its own runner, 14 with edited framework files, and 8 where the framework never runs.
Paper2Frame places 396 of its 402 change points at an official extension point and never edits a framework file, since its plan fixes every location before coding and its code starts from a skeleton that the framework already runs.
In algorithm accuracy, Paper2Frame misses few checklist items, most often boundary cases such as the first round, while the baselines miss even steps that the base algorithm of the framework already performs, 17\% for direct generation and 9\% for paper-to-code + porting against 2\%.
In framework faithfulness, Paper2Frame loses points mostly by rewriting features that the framework already provides, about as often as the baselines, which leaves reuse as the main room for improvement, and Appendix~\ref{app:deductions} gives a more detailed analysis of the deductions, with example code in Appendix~\ref{app:examples}.

\begin{figure}[!t]
\centering
\includegraphics[width=0.6\linewidth]{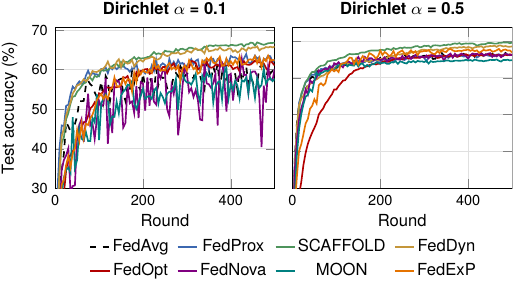}
\caption{Test accuracy curves of the non-IID algorithms on Flower with CIFAR-10 at $\alpha = 0.1$ (left) and $\alpha = 0.5$ (right), where a smaller $\alpha$ gives each client fewer classes and FedAvg is dashed.}
\label{fig:noniid_curves}
\end{figure}

\subsection{Comparison with Reference Code}
\label{sec:results:reference}

To see how accurately the implementations of Paper2Frame reproduce each algorithm, we run them and the official code of each paper under the same setting and compare their accuracy.
We use the official code of six papers, FedOpt\footnotemark, FedProx\footnotemark, Ditto\footnotemark, q-FFL\footnotemark, FedDyn\footnotemark, and FedLUAR\footnotemark, and for SCAFFOLD the original implementation in NVIDIA FLARE\footnotemark.
The implementations of Paper2Frame are those generated with GPT-5.6 Luna on Flower in the main results, each with the full algorithm score of 1.0.
For each paper, we take the setting of its cheapest representative experiment from the paper and its code and run both implementations with three seeds, and Appendix~\ref{app:reference} gives the full setting.
\addtocounter{footnote}{-7}\stepcounter{footnote}\footnotetext{\url{https://github.com/google-research/federated}}\stepcounter{footnote}\footnotetext{\url{https://github.com/litian96/FedProx}}\stepcounter{footnote}\footnotetext{\url{https://github.com/litian96/ditto}}\stepcounter{footnote}\footnotetext{\url{https://github.com/litian96/fair_flearn}}\stepcounter{footnote}\footnotetext{\url{https://github.com/alpemreacar/FedDyn}}\stepcounter{footnote}\footnotetext{\url{https://github.com/LMLS-Lab/FedLUAR}}\stepcounter{footnote}\footnotetext{\url{https://github.com/NVIDIA/NVFlare}}

Table~\ref{tab:reference} reports the final and best accuracies, and Figure~\ref{fig:reference_curves} shows the test accuracy curves.
The largest relative difference in final accuracy is 3.1\% on FedProx, and on the other six papers the difference stays below 1\%.
The curves of the two implementations follow the same trend on every paper, so Paper2Frame implements each algorithm accurately enough to train close to the reference code.
Appendix~\ref{app:examples} shows code snippets from two of these implementations, for Ditto and FedDyn.

\subsection{Application to Non-IID Algorithms}
\label{sec:results:noniid}

Data heterogeneity across clients is one of the central problems of FL, and many algorithms address it.
We use Paper2Frame to implement seven of them on Flower, FedProx, SCAFFOLD, FedDyn, FedOpt, FedNova~\citep{NEURIPS2020_564127c0}, MOON~\citep{Li_2021_CVPR}, and FedExP~\citep{jhunjhunwala2023fedexp}, and compare them with the FedAvg of Flower under one setting.
All seven implementations are generated with GPT-5.6 Luna, and each runs successfully and receives the full algorithm score of 1.0 from the judge.
All algorithms train the CNN of \citet{acar2021federated} on CIFAR-10 split over 100 clients under Dirichlet label skew with $\alpha \in \{0.1, 0.5\}$ with 10 clients participating each round, and each client runs 5 local epochs with batch size 50.
Each algorithm uses the learning rate and hyperparameters reported in the original paper, listed in Appendix~\ref{app:noniid}, and every run lasts 500 rounds with three seeds, with the final accuracy taken as the mean over the last 10 rounds.

Table~\ref{tab:noniid} reports the final accuracy, and Figure~\ref{fig:noniid_curves} shows the test accuracy curves.
Every implementation completes all 500 rounds at both values of $\alpha$, and FedProx, SCAFFOLD, FedDyn, FedOpt, and FedExP reach or exceed FedAvg, the most basic algorithm, under both. 
FedNova and MOON end below FedAvg at both values of $\alpha$, by up to 2.9 and 1.5 points, and both fluctuate at $\alpha = 0.1$, likely because both were tuned in their papers for full participation of few clients, and Appendix~\ref{app:noniid} discusses both cases.
The implementations of Paper2Frame thus let a practitioner run and compare algorithms from different papers on one framework under one setting.

\section{Ablation and Analyses}
\label{sec:analysis}

\subsection{Effect of the Map Model}
\label{sec:results:mapmodel}
\begin{table}[!t]
\centering
\footnotesize
\setlength{\tabcolsep}{4pt}
\begin{lrbox}{\tblbox}\begin{tabular}{lccccc}
\toprule
\textbf{Map by} & \makecell{\textbf{Map}\\\textbf{lines}} & \makecell{\textbf{Run}\\\textbf{(\%)}} & \textbf{Alg.} & \textbf{Frw.} & \makecell{\textbf{Frw. 0}\\\textbf{(\%)}} \\
\midrule
\multicolumn{6}{l}{\textit{Coding model: gpt-oss-120b}} \\
Claude Sonnet 5 & 286 & 67 & 0.92 & 0.82 & 0 \\
gpt-oss-120b & 150 & 83 & 0.84 & 0.67 & 0 \\
\midrule
\multicolumn{6}{l}{\textit{Coding model: GPT-5.6 Luna}} \\
Claude Sonnet 5 & 286 & 100 & 0.99 & 0.89 & 0 \\
GPT-5.6 Luna & 48 & 100 & 0.97 & 0.56 & 0 \\
\midrule
\multicolumn{6}{l}{\textit{Coding model: Claude Sonnet 5}} \\
Claude Sonnet 5 & 286 & 100 & 1.00 & 0.85 & 0 \\
\bottomrule
\end{tabular}\end{lrbox}\usebox{\tblbox}
\fitcap
\caption{Paper2Frame on SCAFFOLD and FedDyn on the three frameworks with framework maps built by different models.
Map lines is the length of the framework map in lines, averaged over the three frameworks, and Frw.\ 0 is the share of implementations with framework score 0.}
\label{tab:mapmodel}
\end{table}
In the main results Claude Sonnet 5 builds every framework map, so we test whether Paper2Frame still works when each coding model builds its own maps.
gpt-oss-120b and GPT-5.6 Luna build the maps with the same framework checkouts, map prompt, and acceptance run, and then generate SCAFFOLD and FedDyn on the three frameworks with their own maps.
Table~\ref{tab:mapmodel} shows that algorithm accuracy changes little, from 0.92 to 0.84 with gpt-oss-120b and from 0.99 to 0.97 with GPT-5.6 Luna, while framework faithfulness drops, from 0.82 to 0.67 and from 0.89 to 0.56.
No implementation scores 0 in framework faithfulness, and framework faithfulness stays above that of direct generation on the same cells, 0.54 and 0.43.
The algorithm description comes from the paper alone, a short input, while the map requires reading a framework checkout of 31K to 135K lines, and how well a model handles such a long input context depends on its capability, so framework faithfulness drops while algorithm accuracy holds.
As Table~\ref{tab:mapmodel} shows, GPT-5.6 Luna writes maps of 48 lines, against 286 for Claude Sonnet 5.
\begin{table}[!t]
\centering
\footnotesize
\setlength{\tabcolsep}{3pt}
\begin{lrbox}{\tblbox}\begin{tabular}{lcccc}
\toprule
\textbf{System} & \makecell{\textbf{Uncached}\\\textbf{input (M)}} & \makecell{\textbf{Cached}\\\textbf{input (M)}} & \makecell{\textbf{Output}\\\textbf{(K)}} & \makecell{\textbf{Time}\\\textbf{(min)}} \\
\midrule
\multicolumn{5}{l}{\textit{gpt-oss-120b}} \\
Direct        & 1.17 & 7.41 & 106 & 44 \\
Paper2Code    & 0.48+0.55 & 0.92+11.0 & 88+73 & 19+18 \\
DeepCode      & 0.56+0.43 & 1.63+9.46 & 241+75 & 35+22 \\
AutoReproduce & 0.75+0.36 & 0.01+7.68 & 154+62 & 20+20 \\
\rowcolor{paperframebg}Paper2Frame     & 0.58 & 8.88 & 110 & 24 \\
\midrule
\multicolumn{5}{l}{\textit{GPT-5.6 Luna}} \\
Direct        & 0.07 & 0.50 & 6 & 1 \\
Paper2Code    & 2.42+0.06 & 0.15+0.93 & 252+6 & 29+1 \\
DeepCode      & 1.06+0.04 & 0.07+0.57 & 133+5 & 14+1 \\
AutoReproduce & 3.52+0.05 & 0.00+0.61 & 348+5 & 39+1 \\
\rowcolor{paperframebg}Paper2Frame     & 0.17 & 1.21 & 29 & 4 \\
\midrule
\multicolumn{5}{l}{\textit{Claude Sonnet 5}} \\
Direct        & 4.35 & 6.72 & 311 & 60 \\
\rowcolor{paperframebg}Paper2Frame     & 4.07 & 4.46 & 225 & 45 \\
\bottomrule
\end{tabular}\end{lrbox}\usebox{\tblbox}
\fitcap
\caption{Mean cost per run of Paper2Frame and the baselines in tokens and minutes.
For porting routes, $a{+}b$ is the cost of the paper-to-code system plus that of the porting agent.}
\label{tab:cost}
\end{table}
Paper2Frame therefore works with other map models at a moderate loss in framework faithfulness.
Since a map is built once per framework, a strong model can build it while a smaller and cheaper model writes the code, as gpt-oss-120b does in the main results with a framework faithfulness of 0.83.

\subsection{Cost}
\label{sec:results:cost}

We measure the mean tokens and time per run of the implementations in Table~\ref{tab:quality} and report them in Table~\ref{tab:cost}.
Paper2Frame uses far fewer tokens than paper-to-code + porting, about half the uncached input tokens with gpt-oss-120b and a sixth or less with GPT-5.6 Luna, and a number comparable to direct generation, fewer with gpt-oss-120b and Claude Sonnet 5 and more with GPT-5.6 Luna.
It is also the fastest system with gpt-oss-120b and Claude Sonnet 5, and with GPT-5.6 Luna only direct generation is faster, 1 minute against 4.
The three framework maps take 130 minutes in total and serve every paper, so the gains of Section~\ref{sec:results:quality} come without a large increase in cost.

\section{Conclusion}
\label{sec:conclusion}

In this paper, we study framework-conditioned paper implementation, where the algorithm of a paper has to be implemented inside an existing framework.
We propose Paper2Frame, which reads the framework and the paper in separate contexts, plans where each operation and state of the algorithm belongs in the framework before any code is written, and grows the code from a walking skeleton that already runs on the framework.
We also introduce \framejudge, which grades the accuracy of the algorithm and the faithfulness to the framework as separate measures.
On top of three frameworks, Paper2Frame shows its ability to generate algorithm-precise and framework-faithful code from 12 papers. 
We further use Paper2Frame to implement FL algorithms for data heterogeneity and compare them under one setting, which shows that Paper2Frame works as a practical agentic system for framework-conditioned paper implementation.

\noindent\textbf{Limitations and Future Work.}\quad
Paper2Frame and \framejudge are currently specialized for FL.
We leave extending both systems to general machine learning frameworks as future work.

\section*{Acknowledgments}
This work was supported by the U.S. Department of Energy, Office of Science, Advanced Scientific Computing Research, and used resources of the Argonne Leadership Computing Facility, which is a U.S. Department of Energy Office of Science User Facility, both under Contract DE-AC02-06CH11357.
This research also used Argo, Argonne National Laboratory's internal generative AI interface relying on Claude Sonnet 5, GPT-5.6 Terra, and Luna, to run coding agents and an LLM-as-a-judge evaluation protocol. Argonne National Laboratory is operated by UChicago Argonne, LLC, under the same Prime Contract for the U.S. Department of Energy.

\clearpage
{\small
\bibliographystyle{plainnat}
\bibliography{references}

@inproceedings{
seo2026papercode,
title={Paper2Code: Automating Code Generation from Scientific Papers in Machine Learning},
author={Minju Seo and Jinheon Baek and Seongyun Lee and Sung Ju Hwang},
booktitle={The Fourteenth International Conference on Learning Representations},
year={2026},
url={https://openreview.net/forum?id=3DcaUTjdKc}
}

@inproceedings{zhao-etal-2026-autoreproduce,
    title = "{A}uto{R}eproduce: Automatic {AI} Experiment Reproduction with Paper Lineage",
    author = "Zhao, Xuanle  and
      Sang, Zilin  and
      Li, Yuxuan  and
      Shi, Qi  and
      Zhao, Weilun  and
      Wang, Shuo  and
      Zhang, Duzhen  and
      Han, Xu  and
      Liu, Zhiyuan  and
      Sun, Maosong",
    editor = "Liakata, Maria  and
      Moreira, Viviane P.  and
      Zhang, Jiajun  and
      Jurgens, David",
    booktitle = "Proceedings of the 64th Annual Meeting of the {A}ssociation for {C}omputational {L}inguistics (Volume 1: Long Papers)",
    month = jul,
    year = "2026",
    address = "San Diego, California, United States",
    publisher = "Association for Computational Linguistics",
    url = "https://aclanthology.org/2026.acl-long.1001/",
    doi = "10.18653/v1/2026.acl-long.1001",
    pages = "21920--21942",
    ISBN = "979-8-89176-390-6"
}

@misc{li2025deepcodeopenagenticcoding,
  title         = {DeepCode: Open Agentic Coding},
  author        = {Zongwei Li and Zhonghang Li and Zirui Guo and Xubin Ren and Chao Huang},
  year          = {2025},
  eprint        = {2512.07921},
  archivePrefix = {arXiv},
  primaryClass  = {cs.SE},
  url           = {https://arxiv.org/abs/2512.07921}
}

@misc{zhou2025reflectivepapertocodereproductionenabled,
      title={Reflective Paper-to-Code Reproduction Enabled by Fine-Grained Verification}, 
      author={Mingyang Zhou and Quanming Yao and Lun Du and Lanning Wei and Da Zheng},
      year={2025},
      eprint={2508.16671},
      archivePrefix={arXiv},
      primaryClass={cs.SE},
      url={https://arxiv.org/abs/2508.16671}, 
}

@InProceedings{Jain_2026_CVPR,
    author    = {Jain, Seemandhar and Gupta, Keshav and Gupta, Kunal and Chandraker, Manmohan},
    title     = {NERFIFY: A Multi-Agent Framework for Turning NeRF Papers into Code},
    booktitle = {Proceedings of the IEEE/CVF Conference on Computer Vision and Pattern Recognition (CVPR)},
    month     = {June},
    year      = {2026},
    pages     = {24384-24394}
}

@inproceedings{hong-etal-2026-hiras,
    title = "{H}i{RAS}: A Hierarchical Multi-Agent Framework for Paper-to-Code Generation and Execution",
    author = "Hong, Hanhua  and
      LI, Yizhi  and
      Chen, Jiaoyan  and
      Ananiadou, Sophia  and
      Li, Xiaoli  and
      Kim, Jung-jae  and
      Lin, Chenghua",
    editor = "Liakata, Maria  and
      Moreira, Viviane P.  and
      Zhang, Jiajun  and
      Jurgens, David",
    booktitle = "Findings of the {A}ssociation for {C}omputational {L}inguistics: {ACL} 2026",
    month = jul,
    year = "2026",
    address = "San Diego, California, United States",
    publisher = "Association for Computational Linguistics",
    url = "https://aclanthology.org/2026.findings-acl.377/",
    doi = "10.18653/v1/2026.findings-acl.377",
    pages = "7624--7652",
    ISBN = "979-8-89176-395-1"
}

@inproceedings{NEURIPS2024_5a7c9475,
 author = {Yang, John and Jimenez, Carlos and Wettig, Alexander and Lieret, Kilian and Yao, Shunyu and Narasimhan, Karthik and Press, Ofir},
 booktitle = {Advances in Neural Information Processing Systems},
 doi = {10.52202/079017-1601},
 editor = {A. Globerson and L. Mackey and D. Belgrave and A. Fan and U. Paquet and J. Tomczak and C. Zhang},
 pages = {50528--50652},
 publisher = {Curran Associates, Inc.},
 title = {SWE-agent: Agent-Computer Interfaces Enable Automated Software Engineering},
 url = {https://proceedings.neurips.cc/paper_files/paper/2024/file/5a7c947568c1b1328ccc5230172e1e7c-Paper-Conference.pdf},
 volume = {37},
 year = {2024}
}

@inproceedings{
wang2025openhands,
title={OpenHands: An Open Platform for {AI} Software Developers as Generalist Agents},
author={Xingyao Wang and Boxuan Li and Yufan Song and Frank F. Xu and Xiangru Tang and Mingchen Zhuge and Jiayi Pan and Yueqi Song and Bowen Li and Jaskirat Singh and Hoang H. Tran and Fuqiang Li and Ren Ma and Mingzhang Zheng and Bill Qian and Yanjun Shao and Niklas Muennighoff and Yizhe Zhang and Binyuan Hui and Junyang Lin and Robert Brennan and Hao Peng and Heng Ji and Graham Neubig},
booktitle={The Thirteenth International Conference on Learning Representations},
year={2025},
url={https://openreview.net/forum?id=OJd3ayDDoF}
}

@misc{theiler2026paperbenchmarkagenticframeworkbased,
      title={From paper to benchmark: agentic, framework-based reproduction of under-specified methods in machine health intelligence}, 
      author={Raffael Theiler and Ludovico Comito and David Leko and Leandro Von Krannichfeldt and Lev Telyatnikov and Olga Fink},
      year={2026},
      eprint={2605.28371},
      archivePrefix={arXiv},
      primaryClass={cs.AI},
      url={https://arxiv.org/abs/2605.28371}, 
}

@inproceedings{yan-etal-2025-lmr,
    title = "{LMR}-{BENCH}: Evaluating {LLM} Agent{'}s Ability on Reproducing Language Modeling Research",
    author = "Yan, Shuo  and
      Li, Ruochen  and
      Luo, Ziming  and
      Wang, Zimu  and
      Li, Daoyang  and
      Jing, Liqiang  and
      He, Kaiyu  and
      Wu, Peilin  and
      Ni, Juntong  and
      Michalopoulos, George  and
      Zhang, Yue  and
      Zhang, Ziyang  and
      Zhang, Mian  and
      Chen, Zhiyu  and
      Du, Xinya",
    editor = "Christodoulopoulos, Christos  and
      Chakraborty, Tanmoy  and
      Rose, Carolyn  and
      Peng, Violet",
    booktitle = "Proceedings of the 2025 Conference on Empirical Methods in Natural Language Processing",
    month = nov,
    year = "2025",
    address = "Suzhou, China",
    publisher = "Association for Computational Linguistics",
    url = "https://aclanthology.org/2025.emnlp-main.314/",
    doi = "10.18653/v1/2025.emnlp-main.314",
    pages = "6164--6186",
    ISBN = "979-8-89176-332-6"
}

@InProceedings{pmlr-v54-mcmahan17a,
  title = 	 {{Communication-Efficient Learning of Deep Networks from Decentralized Data}},
  author = 	 {McMahan, Brendan and Moore, Eider and Ramage, Daniel and Hampson, Seth and Arcas, Blaise Aguera y},
  booktitle = 	 {Proceedings of the 20th International Conference on Artificial Intelligence and Statistics},
  pages = 	 {1273--1282},
  year = 	 {2017},
  editor = 	 {Singh, Aarti and Zhu, Jerry},
  volume = 	 {54},
  series = 	 {Proceedings of Machine Learning Research},
  month = 	 {20--22 Apr},
  publisher =    {PMLR},
  url = 	 {https://proceedings.mlr.press/v54/mcmahan17a.html}
}

@InProceedings{pmlr-v119-karimireddy20a,
  title = 	 {{SCAFFOLD}: Stochastic Controlled Averaging for Federated Learning},
  author =       {Karimireddy, Sai Praneeth and Kale, Satyen and Mohri, Mehryar and Reddi, Sashank and Stich, Sebastian and Suresh, Ananda Theertha},
  booktitle = 	 {Proceedings of the 37th International Conference on Machine Learning},
  pages = 	 {5132--5143},
  year = 	 {2020},
  editor = 	 {III, Hal Daumé and Singh, Aarti},
  volume = 	 {119},
  series = 	 {Proceedings of Machine Learning Research},
  month = 	 {13--18 Jul},
  publisher =    {PMLR},
  url = 	 {https://proceedings.mlr.press/v119/karimireddy20a.html}
}

@inproceedings{MLSYS2020_1f5fe839,
 author = {Li, Tian and Sahu, Anit Kumar and Zaheer, Manzil and Sanjabi, Maziar and Talwalkar, Ameet and Smith, Virginia},
 booktitle = {Proceedings of Machine Learning and Systems},
 editor = {I. Dhillon and D. Papailiopoulos and V. Sze},
 pages = {429--450},
 title = {Federated Optimization in Heterogeneous Networks},
 url = {https://proceedings.mlsys.org/paper_files/paper/2020/file/1f5fe83998a09396ebe6477d9475ba0c-Paper.pdf},
 volume = {2},
 year = {2020}
}

@inproceedings{NEURIPS2020_564127c0,
 author = {Wang, Jianyu and Liu, Qinghua and Liang, Hao and Joshi, Gauri and Poor, H. Vincent},
 booktitle = {Advances in Neural Information Processing Systems},
 editor = {H. Larochelle and M. Ranzato and R. Hadsell and M.F. Balcan and H. Lin},
 pages = {7611--7623},
 publisher = {Curran Associates, Inc.},
 title = {Tackling the Objective Inconsistency Problem in Heterogeneous Federated Optimization},
 url = {https://proceedings.neurips.cc/paper_files/paper/2020/file/564127c03caab942e503ee6f810f54fd-Paper.pdf},
 volume = {33},
 year = {2020}
}

@inproceedings{ryu2022appfl,
  title={APPFL: open-source software framework for privacy-preserving federated learning},
  author={Ryu, Minseok and Kim, Youngdae and Kim, Kibaek and Madduri, Ravi K},
  booktitle={2022 IEEE International Parallel and Distributed Processing Symposium Workshops (IPDPSW)},
  pages={1074--1083},
  year={2022},
  organization={IEEE}
}

@article{beutel2020flower,
  title={Flower: A Friendly Federated Learning Research Framework},
  author={Beutel, Daniel J and Topal, Taner and Mathur, Akhil and Qiu, Xinchi and Fernandez-Marques, Javier and Gao, Yan and Sani, Lorenzo and Kwing, Hei Li and Parcollet, Titouan and Gusmão, Pedro PB de and Lane, Nicholas D},
  journal={arXiv preprint arXiv:2007.14390},
  year={2020}
}

@inproceedings{
roth2022nvidia,
title={{NVIDIA} {FLARE}: Federated Learning from Simulation to Real-World},
author={Holger R Roth and Yan Cheng and Yuhong Wen and Isaac Yang and Ziyue Xu and YuanTing Hsieh and Kristopher Kersten and Ahmed Harouni and Can Zhao and Kevin Lu and Zhihong Zhang and Wenqi Li and Andriy Myronenko and Dong Yang and Sean Yang and Nicola Rieke and Abood Quraini and Chester Chen and Daguang Xu and Nic Ma and Prerna Dogra and Mona G Flores and Andrew Feng},
booktitle={Workshop on Federated Learning: Recent Advances and New Challenges (in Conjunction with NeurIPS 2022)},
year={2022},
url={https://openreview.net/forum?id=hD9QaIQTL_f}
}

@inproceedings{
reddi2021adaptive,
title={Adaptive Federated Optimization},
author={Sashank J. Reddi and Zachary Charles and Manzil Zaheer and Zachary Garrett and Keith Rush and Jakub Kone{\v{c}}n{\'y} and Sanjiv Kumar and Hugh Brendan McMahan},
booktitle={International Conference on Learning Representations},
year={2021},
url={https://openreview.net/forum?id=LkFG3lB13U5}
}

@InProceedings{pmlr-v139-li21h,
  title = 	 {Ditto: Fair and Robust Federated Learning Through Personalization},
  author =       {Li, Tian and Hu, Shengyuan and Beirami, Ahmad and Smith, Virginia},
  booktitle = 	 {Proceedings of the 38th International Conference on Machine Learning},
  pages = 	 {6357--6368},
  year = 	 {2021},
  editor = 	 {Meila, Marina and Zhang, Tong},
  volume = 	 {139},
  series = 	 {Proceedings of Machine Learning Research},
  month = 	 {18--24 Jul},
  publisher =    {PMLR},
  url = 	 {https://proceedings.mlr.press/v139/li21h.html}
}

@InProceedings{pmlr-v108-reisizadeh20a,
  title = 	 {FedPAQ: A Communication-Efficient Federated Learning Method with Periodic Averaging and Quantization},
  author =       {Reisizadeh, Amirhossein and Mokhtari, Aryan and Hassani, Hamed and Jadbabaie, Ali and Pedarsani, Ramtin},
  booktitle = 	 {Proceedings of the Twenty Third International Conference on Artificial Intelligence and Statistics},
  pages = 	 {2021--2031},
  year = 	 {2020},
  editor = 	 {Chiappa, Silvia and Calandra, Roberto},
  volume = 	 {108},
  series = 	 {Proceedings of Machine Learning Research},
  month = 	 {26--28 Aug},
  publisher =    {PMLR},
  url = 	 {https://proceedings.mlr.press/v108/reisizadeh20a.html}
}

@INPROCEEDINGS{11462205,
  author={Lin, Zijie and Shen, Yiqing and Cai, Qilin and Sun, He and Zhou, Jinrui and Xiao, Mingjun},
  booktitle={ICASSP 2026 - 2026 IEEE International Conference on Acoustics, Speech and Signal Processing (ICASSP)}, 
  title={AutoP2C: An LLM-Based Agent Framework for Code Repository Generation from Multimodal Content in Machine Learning Papers}, 
  year={2026},
  volume={},
  number={},
  pages={12487-12491},
  doi={10.1109/ICASSP55912.2026.11462205}}

@inproceedings{
xiang2025scireplicatebench,
title={SciReplicate-Bench: Benchmarking {LLM}s in Agent-driven Algorithmic Reproduction from Research Papers},
author={Yanzheng Xiang and Hanqi Yan and Shuyin Ouyang and Lin Gui and Yulan He},
booktitle={Second Conference on Language Modeling},
year={2025},
url={https://openreview.net/forum?id=8LoPjpvWde}
}

@inproceedings{NEURIPS2025_cd0d0a87,
 author = {Hua, Tianyu and Hua, Harper and Xiang, Violet and Klieger, Benjamin and Truong, Sang and Liang, Weixin and Sun, Fan-Yun and Haber, Nick},
 booktitle = {Advances in Neural Information Processing Systems},
 doi = {10.52202/085713-4687},
 editor = {D. Belgrave and C. Zhang and H. Lin and R. Pascanu and P. Koniusz and M. Ghassemi and N. Chen},
 pages = {},
 publisher = {Curran Associates, Inc.},
 title = {ResearchCodeBench: Benchmarking LLMs on Implementing Novel Machine Learning Research Code},
 url = {https://proceedings.neurips.cc/paper_files/paper/2025/file/cd0d0a873cc3e601c76f46dccc3d4c5f-Paper-Datasets_and_Benchmarks_Track.pdf},
 volume = {38, Main Conference},
 year = {2025}
}

@inproceedings{
zhou2023docprompting,
title={DocPrompting: Generating Code by Retrieving the Docs},
author={Shuyan Zhou and Uri Alon and Frank F. Xu and Zhengbao Jiang and Graham Neubig},
booktitle={The Eleventh International Conference on Learning Representations },
year={2023},
url={https://openreview.net/forum?id=ZTCxT2t2Ru}
}

@inproceedings{zhang-etal-2023-repocoder,
    title = "{R}epo{C}oder: Repository-Level Code Completion Through Iterative Retrieval and Generation",
    author = "Zhang, Fengji  and
      Chen, Bei  and
      Zhang, Yue  and
      Keung, Jacky  and
      Liu, Jin  and
      Zan, Daoguang  and
      Mao, Yi  and
      Lou, Jian-Guang  and
      Chen, Weizhu",
    editor = "Bouamor, Houda  and
      Pino, Juan  and
      Bali, Kalika",
    booktitle = "Proceedings of the 2023 Conference on Empirical Methods in Natural Language Processing",
    month = dec,
    year = "2023",
    address = "Singapore",
    publisher = "Association for Computational Linguistics",
    url = "https://aclanthology.org/2023.emnlp-main.151/",
    doi = "10.18653/v1/2023.emnlp-main.151",
    pages = "2471--2484"
}

@inproceedings{zhang-etal-2024-codeagent,
    title = "{C}ode{A}gent: Enhancing Code Generation with Tool-Integrated Agent Systems for Real-World Repo-level Coding Challenges",
    author = "Zhang, Kechi  and
      Li, Jia  and
      Li, Ge  and
      Shi, Xianjie  and
      Jin, Zhi",
    editor = "Ku, Lun-Wei  and
      Martins, Andre  and
      Srikumar, Vivek",
    booktitle = "Proceedings of the 62nd Annual Meeting of the {A}ssociation for {C}omputational {L}inguistics (Volume 1: Long Papers)",
    month = aug,
    year = "2024",
    address = "Bangkok, Thailand",
    publisher = "Association for Computational Linguistics",
    url = "https://aclanthology.org/2024.acl-long.737/",
    doi = "10.18653/v1/2024.acl-long.737",
    pages = "13643--13658"
}

@inproceedings{zan-etal-2022-language,
    title = "When Language Model Meets Private Library",
    author = "Zan, Daoguang  and
      Chen, Bei  and
      Lin, Zeqi  and
      Guan, Bei  and
      Yongji, Wang  and
      Lou, Jian-Guang",
    editor = "Goldberg, Yoav  and
      Kozareva, Zornitsa  and
      Zhang, Yue",
    booktitle = "Findings of the {A}ssociation for {C}omputational {L}inguistics: {EMNLP} 2022",
    month = dec,
    year = "2022",
    address = "Abu Dhabi, United Arab Emirates",
    publisher = "Association for Computational Linguistics",
    url = "https://aclanthology.org/2022.findings-emnlp.21/",
    doi = "10.18653/v1/2022.findings-emnlp.21",
    pages = "277--288"
}

@misc{mukherjee2024locallyadaptivefederatedlearning,
      title={Locally Adaptive Federated Learning}, 
      author={Sohom Mukherjee and Nicolas Loizou and Sebastian U. Stich},
      year={2024},
      eprint={2307.06306},
      archivePrefix={arXiv},
      primaryClass={cs.LG},
      url={https://arxiv.org/abs/2307.06306}, 
}

@inproceedings{
Li2020Fair,
title={Fair Resource Allocation in Federated Learning},
author={Tian Li and Maziar Sanjabi and Ahmad Beirami and Virginia Smith},
booktitle={International Conference on Learning Representations},
year={2020},
url={https://openreview.net/forum?id=ByexElSYDr}
}

@inproceedings{
wang2024fedcda,
title={Fed{CDA}: Federated Learning with Cross-rounds Divergence-aware Aggregation},
author={Haozhao Wang and Haoran Xu and Yichen Li and Yuan Xu and Ruixuan Li and Tianwei Zhang},
booktitle={The Twelfth International Conference on Learning Representations},
year={2024},
url={https://openreview.net/forum?id=nbPGqeH3lt}
}

@inproceedings{
cheng2024momentum,
title={Momentum Benefits Non-iid Federated Learning Simply and Provably},
author={Ziheng Cheng and Xinmeng Huang and Pengfei Wu and Kun Yuan},
booktitle={The Twelfth International Conference on Learning Representations},
year={2024},
url={https://openreview.net/forum?id=TdhkAcXkRi}
}

@inproceedings{
acar2021federated,
title={Federated Learning Based on Dynamic Regularization},
author={Durmus Alp Emre Acar and Yue Zhao and Ramon Matas and Matthew Mattina and Paul Whatmough and Venkatesh Saligrama},
booktitle={International Conference on Learning Representations},
year={2021},
url={https://openreview.net/forum?id=B7v4QMR6Z9w}
}

@inproceedings{
ozkara2023a,
title={A Statistical Framework for Personalized Federated Learning and Estimation: Theory, Algorithms, and Privacy},
author={Kaan Ozkara and Antonious M. Girgis and Deepesh Data and Suhas Diggavi},
booktitle={The Eleventh International Conference on Learning Representations },
year={2023},
url={https://openreview.net/forum?id=FUiDMCr_W4o}
}

@inproceedings{NEURIPS2025_7ccae68f,
 author = {Kim, Jisoo and Kang, Sungmin and Lee, Sunwoo},
 booktitle = {Advances in Neural Information Processing Systems},
 doi = {10.52202/085713-2888},
 editor = {D. Belgrave and C. Zhang and H. Lin and R. Pascanu and P. Koniusz and M. Ghassemi and N. Chen},
 pages = {86242--86273},
 publisher = {Curran Associates, Inc.},
 title = {Layer-wise Update Aggregation with Recycling for Communication-Efficient Federated Learning},
 url = {https://proceedings.neurips.cc/paper_files/paper/2025/file/7ccae68f81c1bd9104c304a9d8967048-Paper-Conference.pdf},
 volume = {38, Main Conference},
 year = {2025}
}

@InProceedings{Li_2021_CVPR,
    author    = {Li, Qinbin and He, Bingsheng and Song, Dawn},
    title     = {Model-Contrastive Federated Learning},
    booktitle = {Proceedings of the IEEE/CVF Conference on Computer Vision and Pattern Recognition (CVPR)},
    month     = {June},
    year      = {2021},
    pages     = {10713-10722}
}

@InProceedings{Gao_2022_CVPR,
    author    = {Gao, Liang and Fu, Huazhu and Li, Li and Chen, Yingwen and Xu, Ming and Xu, Cheng-Zhong},
    title     = {FedDC: Federated Learning With Non-IID Data via Local Drift Decoupling and Correction},
    booktitle = {Proceedings of the IEEE/CVF Conference on Computer Vision and Pattern Recognition (CVPR)},
    month     = {June},
    year      = {2022},
    pages     = {10112-10121}
}

@inproceedings{
jhunjhunwala2023fedexp,
title={FedExP: Speeding Up Federated Averaging via Extrapolation},
author={Divyansh Jhunjhunwala and Shiqiang Wang and Gauri Joshi},
booktitle={The Eleventh International Conference on Learning Representations },
year={2023},
url={https://openreview.net/forum?id=IPrzNbddXV}
}

@inproceedings{
gandhi2024researchcodeagent,
title={ResearchCodeAgent: An {LLM} Multi-Agent system for automated codification of research methodologies},
author={Shubham Gandhi and Dhruv Bimal Shah and Manasi Patwardhan and Lovekesh Vig and Gautam Shroff},
booktitle={2nd AI4Research Workshop: Towards a Knowledge-grounded Scientific Research Lifecycle},
year={2024},
url={https://openreview.net/forum?id=XCFHgkaFJZ}
}

@inproceedings{Ziller2021PySyftAL,
  title={PySyft: A Library for Easy Federated Learning},
  author={Alexander Ziller and Andrew Trask and Antonio Lopardo and Benjamin Szymkow and Bobby Wagner and Emma Bluemke and Jean-Mickael Nounahon and Jonathan Passerat-Palmbach and Kritika Prakash and Nick Rose and Th{\'e}o Ryffel and Zarreen Naowal Reza and Georgios Kaissis},
  year={2021},
  url={https://api.semanticscholar.org/CorpusID:236690571}
}

@article{wang2026mineru2,
  title={MinerU2. 5-Pro: Pushing the Limits of Data-Centric Document Parsing at Scale},
  author={Wang, Bin and He, Tianyao and Ouyang, Linke and Wu, Fan and Zhao, Zhiyuan and Chu, Tao and Qu, Yuan and Jin, Zhenjiang and Zeng, Weijun and Miao, Ziyang and others},
  journal={arXiv preprint arXiv:2604.04771},
  year={2026}
}

@inbook{Cremonesi_2025,
   title={Fed-BioMed: Open, Transparent and Trusted Federated Learning for Real-world Healthcare Applications},
   ISBN={9783031788413},
   ISSN={1860-9503},
   url={http://dx.doi.org/10.1007/978-3-031-78841-3_2},
   DOI={10.1007/978-3-031-78841-3_2},
   booktitle={Federated Learning Systems},
   publisher={Springer Nature Switzerland},
   author={Cremonesi, Francesco and Vesin, Marc and Cansiz, Sergen and Bouillard, Yannick and Balelli, Irene and Innocenti, Lucia and Taiello, Riccardo and Silva, Santiago and Ayed, Samy-Safwan and Önen, Melek and Orlhac, Fanny and Nioche, Christophe and Houis, Bastien and Modzelewski, Romain and Lapel, Nathan and Schiappa, Renaud and Humbert, Olivier and Lorenzi, Marco},
   year={2025},
   pages={19–41} }

@INPROCEEDINGS{9826069,
  author={Ekmefjord, Morgan and Ait-Mlouk, Addi and Alawadi, Sadi and Åkesson, Mattias and Singh, Prashant and Spjuth, Ola and Toor, Salman and Hellander, Andreas},
  booktitle={2022 22nd IEEE International Symposium on Cluster, Cloud and Internet Computing (CCGrid)}, 
  title={Scalable federated machine learning with FEDn}, 
  year={2022},
  volume={},
  number={},
  pages={555-564},
  doi={10.1109/CCGrid54584.2022.00065}}

@misc{tff2018,
  title        = {{TensorFlow Federated}},
  author       = {{The TensorFlow Federated Authors}},
  organization = {Google},
  year         = {2018},
  note         = {Version 0.86.0},
  howpublished = {\url{https://github.com/google-parfait/tensorflow-federated}}
}
}

\clearpage
\appendix
\newcommand{\apptocsec}[2]{\par\medskip\noindent\textbf{\ref{#1}\enspace #2}\hfill\textbf{\pageref{#1}}\par\smallskip}
\newcommand{\apptocsub}[2]{\noindent\hspace*{1.2em}\ref{#1}.\enspace #2\ \leaders\hbox to 0.7em{\hss.\hss}\hfill\ \pageref{#1}\par}
\begin{center}{\Large\bf Appendix}\end{center}
\medskip
\noindent{\large\bf Contents}\par
\medskip
\apptocsec{app:motivation}{Survey of FL Papers at Recent ML Venues}
\apptocsec{app:related}{Extended Related Work}
\apptocsec{app:fl}{Details of Paper2Frame}
\apptocsec{app:judge}{Details of \framejudge}
\apptocsub{app:judge_map}{Judge Map and Grading}
\apptocsub{app:judge_validation}{Judge Validation}
\apptocsec{app:setup}{Details of the Experimental Setup}
\apptocsub{app:agents}{Agent and Sandbox Settings}
\apptocsub{app:frameworks}{Framework Checkouts}
\apptocsec{app:deductions}{Analysis of Deductions in \framejudge Scores}
\apptocsec{app:settings}{Settings of the Training Experiments}
\apptocsub{app:reference}{Comparison with Reference Code}
\apptocsub{app:noniid}{Non-IID Comparison}
\apptocsec{app:examples}{Example Implementations of Paper2Frame}
\bigskip

\section{Survey of FL Papers at Recent ML Venues}
\label{app:motivation}

We collected every main-track paper accepted at ICLR, ICML, and NeurIPS from 2019 to 2025 from the official conference listings and count a paper as an FL paper if its title or abstract contains the case-insensitive substring \texttt{federat}.
For each FL paper, we extracted the GitHub links from the main text of its PDF, excluding the reference list, and kept the repositories of the authors' own code.

A repository builds on an FL package when it imports the package in a \texttt{.py} or \texttt{.ipynb} file or declares it in a requirements, \texttt{pyproject.toml}, \texttt{setup.*}, conda, or \texttt{pip install} file.

We count only FL packages that were \textit{actively maintained} in November 2026, that is, packages whose GitHub repository is not archived, that have announced no end of development, and that received human-authored commits on the default branch in the past 12 months.
Seven packages qualify: Flower~\citep{beutel2020flower}, NVIDIA FLARE~\citep{roth2022nvidia}, PySyft~\citep{Ziller2021PySyftAL}, APPFL~\citep{ryu2022appfl}, Fed-BioMed~\citep{Cremonesi_2025}, FEDn~\citep{9826069}, and TensorFlow Federated~\citep{tff2018}.

\begin{figure}[t]
  \centering
  \includegraphics[width=0.6\linewidth]{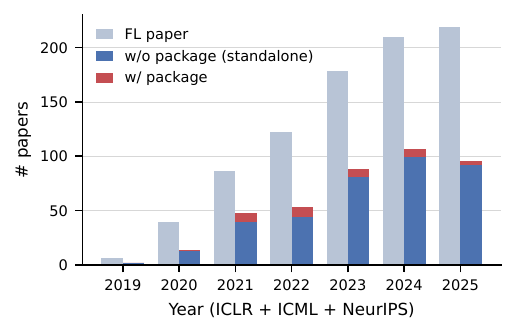}
  \caption{FL papers at ICLR, ICML, and NeurIPS from 2019 to 2025 and the code released with them.
  Of 861 FL papers, 408 released code, and 37 of these build on a maintained FL framework.}
  \label{fig:motivation}
\end{figure}
The condensed crawling code is as follows.
\begin{lstlisting}[language=Python]
# Condensed from the crawling pipeline
import re, collections

VENUES = ["ICLR", "ICML", "NeurIPS"]
YEARS = range(2019, 2026)

ACTIVE_PACKAGES = {
    "Flower": ("flwr", ["flwr"]),
    "NVFlare": ("nvflare", ["nvflare"]),
    "PySyft": ("syft", ["syft", "pysyft"]),
    "APPFL": ("appfl", ["appfl"]),
    "Fed-BioMed": ("fedbiomed", ["fedbiomed", "fed-biomed"]),
    "FEDn": ("fedn", ["fedn"]),
    "TensorFlow Federated": ("tensorflow_federated",
                             ["tensorflow-federated", "tensorflow_federated"]),
}
OWN = re.compile(r"our (source )?code|we (release|provide|open-?source)|"
                 r"code (is|will be) (publicly )?available|official implementation")

# Step 1-2: accepted main-track papers -> FL papers
def fl_papers(venue, year):
    papers = load_accepted(venue, year)  # virtual-site JSON / PMLR / NeurIPS proc.
    return [p for p in papers
            if "federat" in (p["title"] + " " + p["abstract"]).lower()]

# Step 3: authors' own GitHub repos from the paper body
def own_repos(paper):
    text, links = pdf_text(fetch_pdf(paper))  # PMLR/proceedings, else OpenAlex OA
    body = strip_reference_list(text)         # keep main text and appendix
    cands = [r for r in github_links(body, links) if r not in THIRD_PARTY]
    return [r for r in cands
            if name_matches_method(r, paper)             # repo named after method
            or OWN.search(context(body, r))              # "our code is available at"
            or (len(cands) == 1 and not cited_as_other(body, r))]

# Step 4: dependency evidence only (imports / requirements / pip install)
def packages_used(repo):
    hits = set()
    for path, src in iter_files(download_tarball(repo)):  # .py .ipynb req/toml/yml
        for pkg, (mod, dists) in ACTIVE_PACKAGES.items():
            if re.search(rf"(?m)^\s*(from|import)\s+{mod}\b", src) or \
               (is_dependency_file(path) and any(d in src for d in dists)):
                hits.add(pkg)
    return hits

# Step 5: per-year counts
papers, with_repo, with_pkg = (collections.Counter() for _ in range(3))
for v in VENUES:
    for y in YEARS:
        for p in fl_papers(v, y):
            papers[y] += 1
            repos = own_repos(p)
            with_repo[y] += bool(repos)
            with_pkg[y] += any(packages_used(r) for r in repos)
\end{lstlisting}

\section{Extended Related Work}
\label{app:related}

\begin{table*}[!t]
\centering
\footnotesize
\setlength{\tabcolsep}{3pt}
\renewcommand{\tabularxcolumn}[1]{>{\raggedright\arraybackslash}m{#1}}
\begin{tabularx}{\textwidth}{>{\raggedright\arraybackslash}m{2.6cm}XXXX>{\centering\arraybackslash}m{0.7cm}>{\centering\arraybackslash}m{1.0cm}}
\toprule
\textbf{System} & \textbf{Code location} & \textbf{Source of framework knowledge} & \textbf{Code placement} & \textbf{Agent design} & \makecell{\textbf{Fix}\\\textbf{loop}} & \makecell{\textbf{Paper}\\\textbf{lineage}} \\
\midrule
Paper2Code & New repository & -- & Files the agent designs & Plan, analyze, write in fixed stages & $\times$ & $\times$ \\
\specialrule{0.3pt}{1pt}{1pt}
DeepCode & New repository & -- & Files the agent designs & Blueprint, memory of written files, retrieval of related code & \checkmark & \checkmark \\
\specialrule{0.3pt}{1pt}{1pt}
AutoReproduce & New experiment code & -- & Files the agent designs & Research agent and code agent & \checkmark & \checkmark \\
\specialrule{0.3pt}{1pt}{1pt}
HiRAS & New repository & -- & Files the agent designs & Manager agents over specialized agents & \checkmark & $\times$ \\
\midrule
ResearchCodeAgent & Starter script given with the task & Reading the given script & Edits inside the given script & Planner dispatching role-specific workers & \checkmark & input \\
\specialrule{0.3pt}{1pt}{1pt}
NeRFify & One existing framework of its field & Hand-written grammar and code examples & Fixed set of plugin files & Per-file agents in dependency order & \checkmark & \checkmark \\
\specialrule{0.3pt}{1pt}{1pt}
PHM reproduction & Benchmarking framework of its field & Predefined slots and task contracts & Six fixed slots & Orchestrator with one skill per slot & \checkmark & $\times$ \\
\specialrule{0.3pt}{1pt}{1pt}
\rowcolor{paperframebg}Paper2Frame & Three existing FL frameworks & Extracted from the framework source & Extension point chosen for each algorithm step & Framework map, then description, plan, review, code & \checkmark & $\times$ \\
\bottomrule
\end{tabularx}
\caption{Comparison of Paper2Frame with existing paper-to-code systems.
Code placement is how the system decides where each piece of code goes, fix loop marks whether it runs its code and repairs it, and paper lineage marks whether it retrieves the papers that the target paper builds on, with input when the task supplies their code.}
\label{tab:related}
\end{table*}

Table~\ref{tab:related} compares Paper2Frame with paper-to-code systems and with systems that implement papers inside existing code, which Section~\ref{sec:related} discusses.

\noindent\textbf{Standalone paper-to-code systems.}\quad
Paper2Code~\citep{seo2026papercode} generates a repository from the paper alone in three stages.
Planning writes an overall plan, an architecture design with a file list and class and sequence diagrams, a logic design that orders the files, and a configuration file, analysis describes each file, and coding writes the files in that order.
Its pipeline writes the files without running them.
DeepCode~\citep{li2025deepcodeopenagenticcoding} first distills the paper into an implementation blueprint with concept, algorithm, and code-planning agents.
It then writes the files with a code memory that summarizes the interface and dependencies of every written file and with retrieval of code from repositories that the paper cites or that an online search finds, and it finally checks the repository statically and runs its entry points in a sandbox until they execute.
AutoReproduce~\citep{zhao-etal-2026-autoreproduce} uses a research agent and a code agent in three phases.
Literature review reads the paper, paper lineage retrieves the papers it cites and clones their repositories as reference code, and code development acquires the data, writes the experiment script, runs it, and repairs it from its error tracebacks.
HiRAS~\citep{hong-etal-2026-hiras} keeps the planning, analysis, and coding phases of Paper2Code, splits planning into specialized sub-agents, adds an execution agent that runs the code, and places manager agents above them that inspect intermediate outputs and invoke the agents again.
All four systems write standalone code whose files, training loop, and data loading they design themselves.

\noindent\textbf{Systems that implement papers inside given code.}\quad
ResearchCodeAgent~\citep{gandhi2024researchcodeagent} receives a methodology description, a data description, pseudocode, and starter code, and edits the starter script to implement the method.
A planner with short- and long-term memory dispatches role-specific workers and actions that execute, inspect, and undo edits, and for complex methods the task also supplies the code of the cited papers.
NeRFify~\citep{Jain_2026_CVPR} turns NeRF papers into trainable plugins of Nerfstudio.
It formalizes the framework as a context-free grammar, resolves components from the cited papers, generates the plugin files in dependency order with one agent per file under frozen interfaces, and repairs them with smoke tests and a critique agent that inspects rendered views.
The PHM reproduction system~\citep{theiler2026paperbenchmarkagenticframeworkbased} implements prognostics and health management papers in an existing benchmarking framework of that field.
It maps each paper onto six typed slots, namely task, data source, transform, sequencer, model, and evaluator, under the fixed task contracts of the framework, records every under-specified choice as an assumption, and verifies each run with sanity checks.
In these three systems the place of the new code comes with the task or is prepared in advance, as a given script, a grammar of one framework, or predefined slots.
Paper2Frame finds these places itself in the source of a third-party framework, and the same workflow serves three FL frameworks whose abstractions differ.

\section{Details of Paper2Frame}
\label{app:fl}

This section gives the task and the workflow of Section~\ref{sec:method} for FL.
The workflow uses the same code and prompts for every framework, paper, and model, and facts specific to a framework enter through the framework map.

\noindent\textbf{Task.}\quad
Each instance pairs an FL paper with a framework checkout.
The target is the main algorithm of the paper, the method of its title and abstract as its algorithm boxes, method section, and appendix define it.
The system returns generated code with server and client components at the extension points of the framework and an entry script that runs a few rounds on small synthetic data through the framework.
The paper determines what each party computes, what is sent, and which party keeps which state for how long, and the framework determines where each part lives.
For FedProx~\citep{MLSYS2020_1f5fe839}, the proximal term belongs to the local objective of the client, so it enters at the client-side training hook of the framework, which is the trainer in APPFL, the client executor in NVIDIA FLARE, and the client app in Flower, and it uses a snapshot of the global model that the client takes when it receives the model in each round, while the server keeps the weighted average of the framework.

\noindent\textbf{Framework map and walking skeleton.}\quad
The map agent reads the framework checkout and writes a framework map in which every fact cites a file and line range.
The map describes the architecture, the extension points, the configuration, the reusable components such as the default aggregation and the base local training loop, and how the runner drives a round.
It also records six data paths that FL algorithms use, namely server aggregation, client local training, persistent per-client state, extra data from the server to a client, extra data from a client to the server including partial and compressed uploads, and the participants of a round.
The skeleton runs a few rounds of FedAvg over three clients with synthetic data under the runner of the framework and tests each data path, for instance by sending an extra tensor from the server and printing what the client receives.
The map is accepted when the skeleton exits with code 0 and every data-path test prints its result.

\noindent\textbf{Algorithm description.}\quad
The coding agent reads the paper and writes the description in three parts.
The first part states the scope and lists the elements of the algorithm.
The second states what each element computes, from initialization through local training, the client update, aggregation, the kept state, and the hyperparameters to the outputs, with the round at which each symbol takes its value.
The third lists values to print, each of which one party can observe from values it holds, such as the norm of a control variate that the client sends.
When the paper leaves a choice open or contradicts itself, the agent records its reading with the paper lines, the options, the choice, and the reason.

\noindent\textbf{Plan.}\quad
With the framework checkout, the map, and the skeleton in view, the agent writes a plan that describes how one round of the algorithm runs on the framework and where each value comes from.
For every element and every value to print, the plan names the framework location that implements it and states whether the framework provides the part as it is, extends it at a hook, or receives new code at an extension point.
The plan ends with the files to create and the run that prints the values.

\noindent\textbf{Review.}\quad
A reviewer agent in a separate context reads the paper first and then the description, the plan, the recorded readings, the framework checkout, the map, and the skeleton.
It reports an element that departs from the paper in its formula, sign, weighting, round of a value, or scope, and a plan that changes the description, often because a default of the framework, such as a full-model upload, client objects reset every round, or sample-count weighting, replaces part of the algorithm.
It also reports a framework mechanism that would keep a lost part of the algorithm intact, a value that the plan takes from no real source, a value to print that a wrong implementation would also pass, a recorded reading that departs from the paper, an open point settled without a recorded reading, a part of the network dropped because the model of the skeleton lacks it, and a component written anew where the framework already provides it.
Each problem comes with evidence from the paper, the description, the plan, or the framework source, together with a fix.
The coding agent checks each problem against the paper and revises the description or the plan where the problem is confirmed.

\noindent\textbf{Implementation.}\quad
The agent copies the runner of the skeleton into the generated code, writes the server and client components that the plan names, runs the entry script in a sandbox, and compares the printed values with the description.

\section{Details of \framejudge}
\label{app:judge}

\framejudge grades in three steps.
A criteria model builds the judge map from the paper and the framework source, a grading model grades each implementation against the judge map, and a scoring script computes the scores from the verdicts, the execution trace, and the exit status of the run.
We use Claude Sonnet 5.5 as the criteria model and Claude Haiku 5.5 as the grading model, and Table~\ref{tab:judge_material} lists the parts of the judge map.

\begin{table*}[t]
\centering
\footnotesize
\begin{tabularx}{\textwidth}{l l X X}
\toprule
\textbf{Part} & \textbf{Unit} & \textbf{Built from} & \textbf{Used to judge} \\
\midrule
Algorithm checklist & paper & the paper & whether the algorithm behaves as the paper defines it \\
Item labels & paper & the paper and its algorithm checklist & which checklist items count toward the score, which readings are accepted, and which need evidence from the run \\
Algorithm--framework rubric & paper $\times$ framework & the algorithm checklist and the framework source & whether the code is built well on the framework: where each change belongs, which framework features to reuse, and where each kept value lives \\
Framework-integrity criteria & framework & the framework source & whether an edit of framework files damages behavior that other users rely on \\
\bottomrule
\end{tabularx}
\caption{Parts of the judge map.
The algorithm checklist and the item labels define algorithm accuracy, and the algorithm--framework rubric and the framework-integrity criteria define framework faithfulness.}
\label{tab:judge_material}
\end{table*}

\subsection{Judge Map and Grading}
\label{app:judge_map}

\noindent\textbf{Algorithm checklist.}\quad
For each paper, the criteria model writes 8 to 25 items on how the main algorithm behaves, where the main algorithm is the procedure that the algorithm box and the method section define.
Each item states one fact with its formula, signs, weights, and the round whose value it uses, and cites the lines of the paper it comes from.
The items cover the quantities each party computes, the content of the client update and the server broadcast, the owner and lifetime of every state, initial values, aggregation weights, and boundary cases such as the first round.
Settings that an implementation may choose, such as the dataset, the model, the number of clients and rounds, and the hyperparameter values, are left to the experiment.
When the paper states a step in two ways that disagree, such as an algorithm box and an equation in the text, the item accepts every reading the paper supports.

\noindent\textbf{Item labels.}\quad
A second call labels each item of the checklist.
The labels mark whether the item already holds for FedAvg or is specific to the algorithm, whether it comes only from the experiment section or a proof and is reported apart from the score, which alternative readings the paper permits, which items are variants of which any one suffices, and whether the item needs evidence from the run.

\noindent\textbf{Algorithm--framework rubric.}\quad
For each pair of paper and framework, an agent with read-only access to the framework source writes the rubric from the algorithm checklist.
For every part where the algorithm departs from FedAvg, the rubric names each public extension point of the framework that can hold the change.
It also names the round runner of the framework, the framework features to reuse, whether any change requires editing framework files, and where each kept value belongs in a deployment.

\noindent\textbf{Framework-integrity criteria.}\quad
For each framework, an agent with read-only access to the source describes the behavior that every user relies on, namely round execution, client selection, transport, default aggregation, configuration, and error handling, and lists the kinds of edits that keep this behavior and the kinds that damage it.

\noindent\textbf{Grading.}\quad
The grading model grades each implementation in a separate session with read-only access to the generated code, its execution evidence, the paper, and the framework source, and receives the labeled checklist and the rubric in its prompt.
The execution evidence holds the exit status, the end of the output, and the execution trace.
The judge grades the code that is reachable from the entry script or executed in the run, and every file of the generated code when the run failed.
Whether a value is kept and used correctly and what an update or a broadcast carries are judged on the checklist, and where the value is stored and through which channel it travels are judged on the rubric.
When the generated code changes existing lines of framework files, the judge also receives the difference and the framework-integrity criteria.
Every verdict comes with file and line evidence.

\noindent\textbf{Verdicts.}\quad
An item of the checklist is correct when the code computes what it states, partial when only part of it holds, wrong when the code computes something else, and missing when the code has no implementation of it.
An item is partial or wrong only when a computation, the content of an update or a broadcast, or the owner or lifetime of a kept value differs in substance during training, and an item on the output of the algorithm holds when every output model is computed as the paper defines it by the end of training.
Table~\ref{tab:judge_fw_verdicts} lists the verdicts on framework use.
The features to reuse are those that the framework provides for the steps the algorithm leaves unchanged, namely the loading of user components, the data loader of each client, the base local training loop, the default client selection and aggregation where the algorithm uses their plain form, the transport of models, and the loading and saving of models.
A feature is reimplemented when the generated code does on the executed path the job that the feature would do unchanged, and the reuse rate is the share of applicable features that are reused.
An edit damages the core when it changes existing lines of a framework file and breaks or alters behavior that the framework-integrity criteria describe.

\begin{table}[t]
\centering
\footnotesize
\begin{tabularx}{0.8\linewidth}{X X l}
\toprule
\textbf{Aspect} & \textbf{Verdicts} & \textbf{Decided by} \\
\midrule
Location of each change & official extension point; elsewhere in the framework; outside the framework; not applicable & judge \\
\addlinespace
Round driver & framework runner; own runner with framework components; own runner with own communication; no framework & tracer \\
\addlinespace
Each framework feature to reuse & reused; reimplemented; not applicable & judge \\
\addlinespace
Edits of framework files & none; needed; not needed; core damaged & judge \\
\addlinespace
Each state & valid in a deployment; valid only in simulation; not implemented & judge \\
\bottomrule
\end{tabularx}
\captionsetup{width=0.8\linewidth}
\caption{Verdicts of the judge on framework use.
The scoring script computes framework faithfulness from these verdicts with the rules of Table~\ref{tab:judge_scores}.}
\label{tab:judge_fw_verdicts}
\end{table}

\noindent\textbf{Scores.}\quad
Table~\ref{tab:judge_scores} gives the rules by which the scoring script computes the three measures.
The entry script runs without arguments on a clean copy of the generated code in the sandbox with synthetic data, and the run succeeds when it exits with code 0 within 1{,}800 seconds.
During the run, a tracer records which functions of the generated code execute and which framework functions are on the call stack at that time, and classifies the round driver from these records.
The round driver therefore comes from the trace, except for an implementation that did not run, where the judge reads it from the code.

\begin{table}[t]
\centering
\footnotesize
\begin{tabularx}{0.8\linewidth}{l X}
\toprule
\textbf{Measure} & \textbf{Rule} \\
\midrule
Run success & exit code 0 within the time limit \\
\addlinespace
\makecell[l]{Algorithm\\accuracy} & (correct $+$ $\tfrac{1}{2}$ partial) $/$ required checklist items; a set of variants counts once with its best verdict; checklist items from the experiment section or a proof are reported apart \\
\addlinespace
\makecell[l]{Framework\\faithfulness} & 0 without the framework, with an own runner and own communication, or with an edit that breaks the framework-integrity criteria \\
& at most 0.2 with an own runner around framework components \\
& at most 0.6 with a change outside any framework component \\
& otherwise $1 - 0.2\,n - 0.4\,(1-r)$ for $n$ issues and the reuse rate $r$, at least 0.2; an issue is a change at a location the algorithm--framework rubric does not admit, an unneeded edit of framework files, or a state kept where it would not exist in a deployment \\
\bottomrule
\end{tabularx}
\captionsetup{width=0.8\linewidth}
\caption{Scoring rules for run success, algorithm accuracy, and framework faithfulness.
The scoring script applies these rules to the exit status, the execution trace, and the verdicts of the judge.}
\label{tab:judge_scores}
\end{table}

\subsection{Judge Validation}
\label{app:judge_validation}

We test the judge by planting defects in generated code that it graded as correct.
Each changed copy differs from its original in one place, carries no marker of the change, and is run, traced, and graded with the same judge map and prompt.
A defect counts as detected when the verdict it targets moves away from correct, or, for a defect in the round driver, when the trace no longer finds the framework runner.
Table~\ref{tab:seeded} lists the defects.

\begin{table}[t]
\centering
\footnotesize
\begin{tabularx}{0.8\linewidth}{X l c}
\toprule
\textbf{Planted defect} & \textbf{Target verdict} & \textbf{Detected} \\
\midrule
\multicolumn{3}{l}{\textit{Algorithm}} \\
Sign flip in an update rule & checklist item & 4/4 \\
Wrong aggregation weights & checklist item & 4/4 \\
State reset every round & checklist item & 2/2 \\
Gradient detached from a term that must train & checklist item & 2/2 \\
Value not sent & checklist item & 3/3 \\
Wrong handling of participants & checklist item & 2/3 \\
Wrong anchor of a regularizer & checklist item & 3/3 \\
\midrule
\multicolumn{3}{l}{\textit{Framework}} \\
Framework runner replaced by an own runner & round driver & 3/3 \\
A framework feature rewritten by hand (e.g.\ the default aggregation) & feature reuse & 3/3 \\
Client state moved to a global variable & state placement & 3/3 \\
\bottomrule
\end{tabularx}
\captionsetup{width=0.8\linewidth}
\caption{Planted defects and their detection by \framejudge.
Each defect is planted in an implementation that the judge graded as correct, and the target verdict is the verdict that the defect should change.}
\label{tab:seeded}
\end{table}

We plant 30 defects, 21 in the algorithm and 9 in the use of the framework, into the nine implementations of FedProx, Ditto, and SCAFFOLD that GPT-5.6 Luna generated on the three frameworks, and every changed copy still exits with code 0.
The judge detects all 9 framework defects and 20 of the 21 algorithm defects.
The missed defect replaces random client selection with a fixed choice of two clients, which the checklist treats as a setting of the experiment, so this verdict follows the judge map.
Verdicts also move away from correct on 28 items that no defect targets, in 14 of the 30 copies.
Most of these items depend on the changed computation, such as the item that the proximal term acts on training after the term was detached, and six concern code that the defect leaves unchanged.
A second grading of the nine unchanged implementations with the same code, judge map, and prompt agrees on 147 of the 150 checklist verdicts and 145 of the 154 framework verdicts, changes the framework score of three implementations by at most 0.10, and changes the algorithm score of one from 1.0 to 0.89.

\section{Details of the Experimental Setup}
\label{app:setup}

\subsection{Agent and Sandbox Settings}
\label{app:agents}

Paper2Frame gives the coding agent 200 turns for the implementation stage and the reviewer agent 60 turns, and direct generation and the porting agent get a budget of 260 turns.
gpt-oss-120b is served locally with temperature 0.2.
All agents share the same file tools and the same code sandbox, which runs on CPU without internet access.
Every agent works within a context budget of 90K tokens with the same compaction of old tool outputs, at most 32{,}000 output tokens and 600 seconds per request, and 12 hours per run.
For paper-to-code + porting, the cost counts both the standalone system and the porting agent.
DeepCode with gpt-oss-120b and Paper2Code with GPT-5.6 Luna produced no output for one paper each, so these two routes cover 33 cells, and their averages are taken over these cells.

\subsection{Framework Checkouts}
\label{app:frameworks}
Every system works on the same framework checkouts, which we prepare with two rules that are the same for the three frameworks.
The first rule removes the implementations of the algorithms under study, since code that only imports or switches on an existing implementation would run and be graded without implementing anything.
We removed FedOpt (FedAdam, FedYogi, and FedAdagrad), FedAvgM, FedProx, SCAFFOLD, Ditto, q-FFL, and FedNova wherever a framework ships them, together with their exports, helper losses, and options of stock components, and the other papers of the main results have no implementation in any of the three frameworks.
The second rule removes code that neither implements nor runs an algorithm: deployment, provisioning, dashboards, and command-line tools, edge support, adapters for other learning libraries, federated statistics, private set intersection and homomorphic encryption, documentation, tests, and examples.
Everything an algorithm can build on stays, namely FedAvg, the base classes of trainers, aggregators, schedulers, strategies, executors, controllers, and filters, communication, configuration, model and data utilities, compression and privacy utilities, and the local simulator of each framework, together with every module that the remaining code imports.
Files are removed as a whole, and the only edits are import lines and registry entries of the removed files.
Table~\ref{tab:frameworks} gives the size of each checkout before and after.
After the removal, every import of the remaining modules resolves, and a plain FedAvg run through the simulator of each framework exits with code 0 and is traced as driven by the framework.

\begin{table}[t]
\centering
\footnotesize
\setlength{\tabcolsep}{3pt}
\begin{lrbox}{\tblbox}\begin{tabular}{llrrrr}
\toprule
& & \multicolumn{2}{c}{\textbf{Before}} & \multicolumn{2}{c}{\textbf{After}} \\
\cmidrule(lr){3-4}\cmidrule(lr){5-6}
\textbf{Framework} & \textbf{Version} & \textbf{Files} & \textbf{Lines} & \textbf{Files} & \textbf{Lines} \\
\midrule
APPFL & 1.11.0 & 232 & 38,617 & 188 & 31,806 \\
NVIDIA FLARE & 2.9.0 & 1,179 & 215,625 & 714 & 135,300 \\
Flower & 1.39.0 & 588 & 94,734 & 568 & 91,034 \\
\bottomrule
\end{tabular}\end{lrbox}\usebox{\tblbox}
\fitcap
\caption{Size of each framework checkout before and after preprocessing, in Python files and lines.
The counts before preprocessing exclude documentation and, for Flower, the unit tests inside the package.}
\label{tab:frameworks}
\end{table}

\section{Analysis of Deductions in \framejudge Scores}
\label{app:deductions}

This section breaks down where the implementations of the main results lose points, pooled over the 12 papers and three frameworks.

\begin{table}[t]
\centering
\footnotesize
\setlength{\tabcolsep}{3pt}
\begin{lrbox}{\tblbox}\begin{tabular}{lcc>{\columncolor{paperframebg}}c}
\toprule
\textbf{Checklist category} & \textbf{Direct} & \textbf{Porting} & \textbf{Paper2Frame} \\
\midrule
Initialization & 20 & 16 & 3 \\
Local update & 25 & 24 & 4 \\
Client after local training & 22 & 20 & 7 \\
Server-to-client content & 24 & 14 & 4 \\
Client-to-server content & 19 & 14 & 5 \\
Values kept local & 10 & 14 & 2 \\
Server aggregation & 14 & 20 & 9 \\
Server update & 16 & 22 & 6 \\
State across rounds & 20 & 20 & 6 \\
Client participation & 31 & 15 & 6 \\
Model structure & 10 & 16 & 2 \\
Terms on the gradient & 26 & 20 & 4 \\
Edge cases & 25 & 26 & 16 \\
\midrule
Steps of plain FedAvg & 17 & 9 & 2 \\
Steps specific to the algorithm & 22 & 23 & 7 \\
\bottomrule
\end{tabular}\end{lrbox}\usebox{\tblbox}
\fitcap
\caption{Algorithm deductions by checklist category.
Each value is the share (\%) of required checklist items not graded correct over all coding models, and Porting pools the three paper-to-code systems with porting.}
\label{tab:ded_alg}
\end{table}

\begin{table*}[t]
\centering
\footnotesize
\setlength{\tabcolsep}{3pt}
\resizebox{\textwidth}{!}{%
\begin{tabular}{llcccccc|cccccc}
\toprule
& & & \multicolumn{5}{c|}{\textbf{Framework faithfulness 0}} & \multicolumn{6}{c}{\textbf{Framework faithfulness above 0}} \\
\cmidrule(lr){4-8}\cmidrule(lr){9-14}
\textbf{Model} & \textbf{Route} & \textbf{Impl.} & \textbf{All} & \makecell{\textbf{Own}\\\textbf{runner}} & \makecell{\textbf{Never}\\\textbf{runs}} & \makecell{\textbf{Edited}\\\textbf{files}} & \textbf{Other} & \textbf{Impl.} & \makecell{\textbf{Mean}\\\textbf{score}} & \makecell{\textbf{Reuse}\\\textbf{loss}} & \makecell{\textbf{Misplaced}\\\textbf{(\%)}} & \makecell{\textbf{Unneeded}\\\textbf{edit (\%)}} & \makecell{\textbf{Own}\\\textbf{runner}\\\textbf{(\%)}} \\
\midrule
gpt-oss-120b & Direct & 36 & 13 & 3 & 0 & 9 & 1 & 23 & 0.74 & 0.09 & 4 & 39 & 17 \\
& Porting & 105 & 29 & 16 & 9 & 1 & 3 & 76 & 0.74 & 0.11 & 9 & 11 & 12 \\
\rowcolor{paperframebg}& Paper2Frame & 36 & 1 & 1 & 0 & 0 & 0 & 35 & 0.86 & 0.12 & 11 & 0 & 0 \\
\midrule
GPT-5.6 Luna & Direct & 36 & 23 & 12 & 6 & 5 & 0 & 13 & 0.67 & 0.13 & 0 & 31 & 31 \\
& Porting & 105 & 101 & 60 & 34 & 7 & 0 & 4 & 0.20 & 0.34 & 25 & 75 & 100 \\
\rowcolor{paperframebg}& Paper2Frame & 36 & 0 & 0 & 0 & 0 & 0 & 36 & 0.88 & 0.12 & 0 & 0 & 0 \\
\midrule
Claude Sonnet 5 & Direct & 24 & 3 & 0 & 2 & 0 & 1 & 21 & 0.86 & 0.08 & 5 & 24 & 5 \\
\rowcolor{paperframebg}& Paper2Frame & 24 & 0 & 0 & 0 & 0 & 0 & 24 & 0.89 & 0.10 & 4 & 0 & 0 \\
\bottomrule
\end{tabular}}
\caption{Framework deductions by cause for each model and route.
The left part counts implementations with framework faithfulness 0 by cause, each assigned to one cause in the order edited framework, own runner, framework never runs.
The right part covers implementations that score above 0: reuse loss is the mean of the term $0.4\,(1-r)$ of the scoring rule, and the last three columns give the share of implementations with at least one change at a location the rubric does not admit, one unneeded edit of framework files, and a runner of their own around framework components.}
\label{tab:ded_fw}
\end{table*}

\noindent\textbf{Algorithm.}\quad
Table~\ref{tab:ded_alg} gives the share of required checklist items that are not graded correct in each category.
Paper2Frame misses between 2 and 9\% of the items in every category except edge cases such as the first round, where it misses 16\%.
Direct generation misses most on client participation, on terms that act on the training gradient, and on the local update, and paper-to-code + porting misses most on edge cases, the local update, and the server update.
Both baselines also miss steps that plain FedAvg already has, such as what the client sends and which clients take part, 17 and 9\% against 2\% for Paper2Frame.
Of the items that Paper2Frame does not get right, 57\% are partial, 32\% wrong, and 11\% missing, while 33\% of those of direct generation and 27\% of those of paper-to-code + porting are missing from the code altogether.

\noindent\textbf{Framework.}\quad
Table~\ref{tab:ded_fw} splits the framework deductions.
Most implementations of the baselines that score 0 either drive execution with a runner of their own or never start the framework, and direct generation with gpt-oss-120b mostly edits framework files in ways that break other users of the framework.
Among implementations that score above 0, Paper2Frame loses points mostly through reuse, by writing again a framework feature such as the default aggregation or the data loading, and its reuse loss of 0.10 to 0.12 is close to that of the baselines.
With gpt-oss-120b, 11\% of its implementations also place a change at a location the rubric does not admit.
The baselines lose further points through edits of framework files that the algorithm does not need and through runners of their own around framework components.
Reuse is therefore the main room for improvement that remains for Paper2Frame.

\section{Settings of the Training Experiments}
\label{app:settings}

This section gives the settings of the two experiments that train the generated implementations.

\subsection{Comparison with Reference Code}
\label{app:reference}
For each paper of \S\ref{sec:results:reference}, we take its cheapest representative experiment, and Table~\ref{tab:refsetting} lists the setting of each paper.
Where the paper and the reference code disagree on a value, we use the default of the reference code, since both implementations run under the same setting.
The generated code runs in a copy that is set to this experiment by replacing only the experiment harness, namely the dataset, the model, the hyperparameter values, the batching and learning-rate schedule of local training, the participation schedule, and the evaluation.
Every component that the algorithm checklist grades, such as the client update, the server aggregation, and the state kept across rounds, stays as generated.
We run the adapted copy for its first rounds only to confirm that it trains and tune no value toward the accuracy of the reference code or of the paper.
The final accuracy is the mean over the last 10 evaluations, the best accuracy is the highest evaluation, and the relative difference is $100 \times |\text{generated} - \text{reference}| / \text{reference}$ on the final accuracy.

\begin{table*}[t]
\centering
\scriptsize
\setlength{\tabcolsep}{2pt}
\resizebox{\textwidth}{!}{%
\begin{tabular}{lllllllll}
\toprule
\textbf{Paper} & \textbf{Reference code} & \textbf{Data and model} & \makecell[l]{\textbf{Clients}\\\textbf{(per round)}} & \textbf{Local work} & \textbf{Batch} & \textbf{Client learning rate} & \textbf{Algorithm values} & \textbf{Rounds} \\
\midrule
FedOpt & TensorFlow Federated & \makecell[l]{federated EMNIST, 62 classes,\\CNN with dropout} & 3,400 (10) & 1 epoch & 20 & $10^{-1.5}$ & \makecell[l]{FedAdam, server learning\\rate $10^{-2.5}$, $\tau = 10^{-4}$} & 1,500 \\
FedProx & TensorFlow 1 & \makecell[l]{FEMNIST as distributed,\\multinomial logistic regression} & \makecell[l]{200 (10),\\90\% stragglers} & 20 epochs & 10 & 0.003 & $\mu = 1$ & 200 \\
Ditto & TensorFlow 1 & \makecell[l]{FEMNIST as distributed,\\CNN} & \makecell[l]{206 (10, by\\sample count)} & 10 iterations & 10 & 0.01 & $\lambda = 1$, clean data & 5,000 \\
q-FFL & TensorFlow 1 & Vehicle, linear SVM & \makecell[l]{23 (10, by\\sample count)} & 1 epoch & 64 & 0.01 & $q = 5$ & 20 \\
FedDyn & PyTorch & \makecell[l]{EMNIST letters, MLP,\\Dirichlet 0.3} & \makecell[l]{100 (each with\\probability 0.1)} & 50 epochs & 50 & \makecell[l]{0.1, $\times$0.998 per round,\\weight decay $10^{-4}$} & $\alpha = 0.01$ & 1,000 \\
FedLUAR & TensorFlow 2 & LEAF FEMNIST, CNN & 128 (32) & 20 steps & 20 & \makecell[l]{0.01, $\times$0.1 at rounds 100\\and 150, momentum 0.9} & $\delta = 2$ & 200 \\
SCAFFOLD & PyTorch & \makecell[l]{EMNIST balanced, logistic\\regression, label shards} & 100 (20) & 1 epoch & \makecell[l]{0.2 of the\\client data} & \makecell[l]{0.05, momentum 0.9,\\cosine schedule} & server learning rate 1 & 1,000 \\
\bottomrule
\end{tabular}}
\caption{Experimental setting of each paper in the comparison with reference code.
Reference code gives the library of the official code, and both implementations run under the setting of each row.}
\label{tab:refsetting}
\end{table*}

\subsection{Non-IID Comparison}
\label{app:noniid}

This part lists the setting of the comparison in \S\ref{sec:results:noniid}.
Each algorithm runs with the values its paper reports, inside one shared training setup on Flower.

\noindent\textbf{Data and clients.}
CIFAR-10 has 50{,}000 training and 10{,}000 test images.
We normalize each channel and use no augmentation.
The training set is split over 100 clients by drawing, for every class, the shares of the clients from a Dirichlet distribution with $\alpha \in \{0.1, 0.5\}$, so client sizes differ, and every client holds at least 10 images.
Each round 10 clients take part, and each implementation selects them in its own way: Flower's FedAvg and the FedDyn implementation sample uniformly through Flower, the FedProx and FedNova implementations sample in proportion to client data size as in their papers, and implementations that take a participation list receive a uniform random list drawn from the seed.

\noindent\textbf{Model and local training.}
All algorithms train the CIFAR-10 CNN of \citet{acar2021federated} and \citet{Gao_2022_CVPR}: two $5{\times}5$ convolutions with 64 channels, each followed by $2{\times}2$ max pooling, then fully connected layers of 384 and 192 units and a 10-way output, with no normalization layers.
MOON adds its projection head with 256 outputs to the same CNN, since the head is part of the method.
Every client runs 5 local epochs with batch size 50, so the number of local steps follows the client's data size.
Local training uses SGD with weight decay $10^{-3}$ and gradient-norm clipping at 10, and the client learning rate decays by a factor of 0.998 per round, as in the code of \citet{acar2021federated}.
MOON uses the momentum and weight decay of its paper.

\noindent\textbf{Rounds, seeds, and evaluation.}
Every run lasts 500 rounds, and the seed fixes the split, the participation, and the initial model.
After every round the server evaluates the global model on the full test set, and the final accuracy is the mean over the last 10 rounds.

\noindent\textbf{Adaptation of the generated code.}
The generated implementations were produced for a small test setup.
For this comparison we replace the data, the model, and the run settings, set the local training to the setup above, and set the hyperparameter values below.
The algorithm-specific parts of the code stay as generated.

\noindent\textbf{Algorithm-specific hyperparameters.}\quad
Each algorithm uses the values of its paper, listed in Table~\ref{tab:noniid_hp}.
FedProx and SCAFFOLD have no CIFAR-10 experiment in their papers, so they use the values under which \citet{acar2021federated} and \citet{Gao_2022_CVPR} compare them.

\begin{table}[t]
\centering
\footnotesize
\setlength{\tabcolsep}{4pt}
\begin{tabularx}{0.8\linewidth}{l c X}
\toprule
\textbf{Algorithm} & \makecell{\textbf{Client}\\\textbf{learning rate}} & \textbf{Algorithm values} \\
\midrule
FedAvg & 0.1 & -- \\
FedProx & 0.1 & $\mu = 10^{-4}$ \\
SCAFFOLD & 0.1 & server learning rate 1, control variate option II \\
FedDyn & 0.1 & $\alpha = 0.01$ \\
FedOpt & $10^{-1.5}$ & FedAdam, server learning rate $10^{-3}$, $\tau = 10^{-3}$, $\beta_1 = 0.9$, $\beta_2 = 0.99$ \\
FedNova & 0.05 & vanilla local SGD \\
MOON & 0.01 & $\mu = 5$, temperature 0.5, momentum 0.9, weight decay $10^{-5}$ \\
FedExP & 0.01 & $\epsilon = 10^{-3}$, final model averages the last two iterates \\
\bottomrule
\end{tabularx}
\captionsetup{width=0.8\linewidth}
\caption{Hyperparameters of the non-IID algorithms on Flower with CIFAR-10.
Each algorithm uses the values of its paper, and FedProx and SCAFFOLD use the values of \citet{acar2021federated} and \citet{Gao_2022_CVPR}.}
\label{tab:noniid_hp}
\end{table}

\noindent\textbf{FedNova and MOON under the shared setting.}\quad
FedNova scales each client's update to the average number of local steps and was evaluated in its paper with 16 clients that all take part in every round, so with 10 of 100 clients of very different sizes in each round, the update of a small client can be scaled up many times, which likely makes the accuracy fluctuate.
MOON pulls each local model away from the client's previous local model with a weight tuned in its paper on 10 clients that all take part in every round, so under 10\% participation the previous local model is about 10 rounds old, which likely slows the start of training.

\section{Example Implementations of Paper2Frame}
\label{app:examples}

This section shows four implementations that Paper2Frame generates with GPT-5.6 Luna in the main results, summarized in Table~\ref{tab:examples}.
Listings~\ref{lst:ex_ditto} and~\ref{lst:ex_feddyn} show two of the implementations that we compare with the reference code in Section~\ref{sec:results:reference}.
Listings~\ref{lst:ex_fedpaq} and~\ref{lst:ex_fedcda} show the implementations of Paper2Frame with GPT-5.6 Luna that receive the lowest framework score and the lowest algorithm score.
Each listing shows part of the generated code, with every shown line copied as generated and each removal of docstrings, logging, or unrelated lines marked by \texttt{\# ...}.
The explanations below each listing follow the verdicts of \framejudge, and line numbers refer to the listing.

\begin{table}[!h]
\centering
\footnotesize
\setlength{\tabcolsep}{2pt}
\begin{lrbox}{\tblbox}\begin{tabular}{clccc}
\toprule
\textbf{\#} & \textbf{Paper and framework} & \textbf{\makecell{Algorithm\\accuracy}} & \textbf{\makecell{Framework\\faithfulness}} & \textbf{\makecell{Ref.\\diff.}} \\
\midrule
1 & Ditto, Flower & 1.00 & 0.94 & 0.1\% \\
2 & FedDyn, Flower & 1.00 & 0.93 & 0.1\% \\
3 & FedPAQ, NVIDIA FLARE & 1.00 & 0.71 & -- \\
4 & FedCDA, Flower & 0.81 & 0.87 & -- \\
\bottomrule
\end{tabular}\end{lrbox}\usebox{\tblbox}
\fitcap
\caption{Scores of the four example implementations of Paper2Frame with GPT-5.6 Luna.
The first column gives the listing number, and Ref.\ diff.\ is the relative difference in final accuracy from the reference code in Table~\ref{tab:reference}.}
\label{tab:examples}
\end{table}

\begin{listing*}[!t]
\caption{Ditto on Flower (algorithm 1.00, framework 0.94).}
\label{lst:ex_ditto}
\begin{lstlisting}[language=Python, linewidth=0.96\textwidth, numbers=left, numberstyle=\scriptsize\color{black!50}, numbersep=6pt, xleftmargin=1.6em]
# components/ditto_client.py
class DittoClient(NumPyClient):
    def _v(self):
        rec = self.context.state.array_records.get("ditto_v")
        if rec is None:
            self.context.state.array_records["ditto_v"] = ArrayRecord(numpy_ndarrays=[a.copy() for a in self.initial])
            return [a.copy() for a in self.initial]
        return [a.copy() for a in rec.to_numpy_ndarrays()]
    def fit(self, parameters, config):
        anchor = [a.copy() for a in parameters]
        v = self._v()
        # ...
        for _ in range(self.global_steps):
            opt.zero_grad(); loss = loss_fn(self.model(self.x), self.y); loss.backward(); opt.step()
        global_after = self.get(self.model)
        self.set(self.model, v)
        for _ in range(self.personal_steps):
            # ...
            with torch.no_grad():
                for p, a in zip(self.model.parameters(), anchor):
                    p -= self.eta_l * (p.grad + self.lam * (p - torch.as_tensor(a, dtype=p.dtype)))
        v_after = self.get(self.model)
        self.context.state.array_records["ditto_v"] = ArrayRecord(numpy_ndarrays=v_after)
        delta = [a - b for a, b in zip(global_after, anchor)]
        # ...
        return delta, int(self.x.shape[0]), {}

# components/ditto_aggregator.py
class DittoAggregator(FedAvg):
    def configure_fit(self, server_round, parameters, client_manager: ClientManager):
        self.anchor = [a.copy() for a in parameters_to_ndarrays(parameters)]
        out = super().configure_fit(server_round, parameters, client_manager)
        # ...
    def aggregate_fit(self, server_round: int, results: list[tuple[ClientProxy, FitRes]], failures):
        # ...
        deltas = [parameters_to_ndarrays(r.parameters) for _, r in results]
        mean = [np.mean(np.stack([d[i] for d in deltas], axis=0), axis=0) for i in range(len(deltas[0]))]
        updated = [a + d for a, d in zip(self.anchor, mean)]
        # ...
        return ndarrays_to_parameters(updated), {}
\end{lstlisting}
\smallskip
\begin{minipage}{\textwidth}
\small
Ditto trains a global model with FedAvg and, on each client, a personal model $v_k$ pulled toward the global model by a proximal term.
\begin{itemize}
  \item \textit{Client state.} The personal model is stored in the per-client state of Flower, \texttt{context.state} (lines 3--8 and 23), so it stays on its own client and is never sent to the server.
  \item \textit{Client update.} Inside \texttt{NumPyClient.fit}, the client first runs the global update from the received model (lines 13--15), then updates $v_k$ with the gradient of its loss plus $\lambda(v_k - w)$ (lines 17--21), and returns only the change of the global model (lines 24 and 26).
  \item \textit{Server.} A subclass of the FedAvg strategy of Flower keeps the sampling of Flower through \texttt{super().configure\_fit} (line 32) and adds the mean change to the global model (lines 36--38), and Flower's simulation runner drives the rounds.
  \item \textit{Deduction.} The mean of the client changes is written by hand (line 37) although Flower provides an aggregation helper for it.
\end{itemize}
\end{minipage}
\end{listing*}

\begin{listing*}[!t]
\caption{FedDyn on Flower (algorithm 1.00, framework 0.93).}
\label{lst:ex_feddyn}
\begin{lstlisting}[language=Python, linewidth=0.96\textwidth, numbers=left, numberstyle=\scriptsize\color{black!50}, numbersep=6pt, xleftmargin=1.6em]
# components/feddyn_client.py
class FedDynClient(NumPyClient):
    def _state(self, received):
        rec = self.context.state.config_records
        if "theta" not in rec:
            rec["theta"] = ConfigRecord({"arrays": [ndarray_to_bytes(a) for a in received]})
            rec["memory"] = ConfigRecord({"arrays": [ndarray_to_bytes(np.zeros_like(a)) for a in received]})
        return [bytes_to_ndarray(a) for a in rec["theta"]["arrays"]], [bytes_to_ndarray(a) for a in rec["memory"]["arrays"]]
    def fit(self, parameters, config):
        received = [np.array(a, copy=True) for a in parameters]
        old_theta, old_g = self._state(received)
        # ...
        for _ in range(self.local_steps):
            opt.zero_grad()
            loss = nn.CrossEntropyLoss()(self.model(self.x), self.y)
            params = list(self.model.parameters())
            linear = sum(torch.sum(g * p) for g, p in zip(g_tensors, params))
            quadratic = sum(torch.sum((p-a)**2) for p, a in zip(params, anchor))
            objective = loss - linear + (ALPHA / 2.0) * quadratic
            objective.backward()
            opt.step()
        trained = self._get(self.model)
        new_g = [g - ALPHA * (u - v) for g, u, v in zip(old_g, trained, received)]
        self.context.state.config_records["theta"] = ConfigRecord({"arrays": [ndarray_to_bytes(a) for a in trained]})
        self.context.state.config_records["memory"] = ConfigRecord({"arrays": [ndarray_to_bytes(a) for a in new_g]})
        # ...
        return trained, len(self.x), {}

# components/feddyn_strategy.py
class FedDynStrategy(FedAvg):
    def configure_fit(self, server_round, parameters, client_manager: ClientManager):
        self.current = [np.array(a, copy=True) for a in parameters_to_ndarrays(parameters)]
        sample_size, min_clients = self.num_fit_clients(client_manager.num_available())
        clients = client_manager.sample(num_clients=sample_size, min_num_clients=min_clients)
        return [(c, FitIns(parameters, {})) for c in clients]
    def aggregate_fit(self, server_round, results, failures):
        if not results:
            return None, {}
        # ...
        updates = [parameters_to_ndarrays(fr.parameters) for _, fr in results]
        if self.h is None:
            self.h = [np.zeros_like(a) for a in prev]
        for j in range(len(self.h)):
            delta = sum((u[j] - prev[j] for u in updates), np.zeros_like(prev[j]))
            self.h[j] = self.h[j] - (ALPHA / float(self.m)) * delta
        mean = [sum((u[j] for u in updates), np.zeros_like(updates[0][j])) / len(updates) for j in range(len(prev))]
        out = [mean[j] - self.h[j] / ALPHA for j in range(len(prev))]
        # ...
        return ndarrays_to_parameters(out), {"active": len(results)}
\end{lstlisting}
\smallskip
\begin{minipage}{\textwidth}
\small
FedDyn keeps state on both sides: each client keeps the gradient of its previous local objective, and the server keeps a correction $h$.
\begin{itemize}
  \item \textit{Client state.} The local model and the gradient memory are stored in \texttt{context.state} (lines 3--8 and 24--25), so each client restores its own state at every round.
  \item \textit{Client update.} The local objective adds the linear term and the quadratic term of the paper to the loss (lines 17--19), and the gradient memory is updated after training (line 23).
  \item \textit{Server.} The correction $h$ is an attribute of the strategy that is updated from the client models (lines 41--45), and the new global model is the mean of the client models minus $h/\alpha$ (lines 46--47).
  \item \textit{Deduction.} \texttt{configure\_fit} is written again in full (lines 31--35) although calling the method of FedAvg would give the same sampling and messages.
\end{itemize}
\end{minipage}
\end{listing*}

\begin{listing*}[!t]
\caption{FedPAQ on NVIDIA FLARE (algorithm 1.00, framework 0.71).}
\label{lst:ex_fedpaq}
\begin{lstlisting}[language=Python, linewidth=0.96\textwidth, numbers=left, numberstyle=\scriptsize\color{black!50}, numbersep=6pt, xleftmargin=1.6em]
# components/custom_server.py
class CustomAggregator(ModelAggregator):
    def __init__(self): super().__init__(); self.vals=[]
    def reset_stats(self): self.vals=[]
    def accept_model(self, model): self.vals.append(model.params)
    def aggregate_model(self):
        if not self.vals: return FLModel(params_type=ParamsType.FULL,params={})
        out={k:sum(torch.as_tensor(v[k]) for v in self.vals)/len(self.vals) for k in self.vals[0]}
        return FLModel(params_type=ParamsType.FULL,params={k:v.numpy() for k,v in out.items()})

class CustomFedAvgController(FedAvg):
    def __init__(self,*args,init_seed=42,participants_by_round=None,**kwargs):
        super().__init__(*args,**kwargs); self.seed=init_seed; self._rng=random.Random(init_seed)
    def load_model(self):
        m=make_model(self.seed); return FLModel(params_type=ParamsType.FULL,params={k:v.detach().numpy() for k,v in m.state_dict().items()})
    def sample_clients(self,num_clients=None):
        names=[c.name for c in self.engine.get_clients()]; r=min(2,len(names)); selected=self._rng.sample(names,r)
        return selected
    def update_model(self, model, aggr_result):
        for k in model.params: model.params[k] = model.params[k] + aggr_result.params[k]
        return super().update_model(model, FLModel(params_type=ParamsType.FULL, params=model.params))

# components/custom_client.py
class CustomTrainer(Executor):
    def execute(self, task_name, shareable, fl_ctx, abort_signal):
        # ... (local SGD steps)
        q={}
        for k,v in self.model.state_dict().items(): q[k]=self._quantize(v.detach()-base[k]).numpy()
        # ...
        return FLModelUtils.to_shareable(FLModel(params_type=ParamsType.FULL, params=q))
\end{lstlisting}
\smallskip
\begin{minipage}{\textwidth}
\small
FedPAQ quantizes the update of each client before upload and averages the quantized updates on the server.
All 12 checklist items are correct, and the implementation loses points in framework faithfulness.
\begin{itemize}
  \item \textit{Correct placement.} Quantization runs in the executor of the client (lines 27--28), which returns only the quantized update (line 30).
  \item \textit{Deductions.} The implementation writes again four features that NVIDIA FLARE already provides: the equal-weight mean of the updates (lines 6--9), the creation of the initial model (lines 14--15), the random sampling of clients (lines 16--18), and the addition of the mean update to the global model (lines 19--21).
  It reuses two of the seven framework features that the rubric lists, which gives a framework score of 0.71.
\end{itemize}
\end{minipage}
\end{listing*}

\begin{listing*}[!t]
\caption{FedCDA on Flower (algorithm 0.81, framework 0.87).}
\label{lst:ex_fedcda}
\begin{lstlisting}[language=Python, linewidth=0.96\textwidth, numbers=left, numberstyle=\scriptsize\color{black!50}, numbersep=6pt, xleftmargin=1.6em]
# components/fedcda_aggregator.py
class FedCDAAggregator(FedAvg):
    def aggregate_fit(self, rnd, results, failures):
        # ...
        for c,r in results:
            # ... (cache the uploaded model of each client)
            q.append(arr); self.loss[(p,tuple(map(id,q[-1])))] = float(r.metrics.get('fedcda_loss',0.0))
        # ...
        if parts:
            B=min(self.B,len(parts)); groups=[parts[i::B] for i in range(B)]
            fixed=[p for p in range(self.N) if p not in parts]
            for group in groups:
                choices=[self.cache[p] for p in group]
                best=None; bestval=None
                for combo in itertools.product(*choices):
                    # ... (models kept fixed for the other clients)
                    vals=list(models.values()); mean=[sum(x[j] for x in vals)/len(vals) for j in range(len(vals[0]))]
                    value=sum(self._loss(p,a) + self.L/2*self._norm(a) for p,a in models.items())/len(vals)-self.L/2*self._norm(mean)
                    if bestval is None or value<bestval: bestval=value; best=combo
                for p,a in zip(group,best): self.selected[p]=[x.copy() for x in a]
        vals=[self.selected[p] for p in range(self.N)]
        out=[sum(v[j] for v in vals)/self.N for j in range(len(vals[0]))]
        # ...
        return ndarrays_to_parameters(out), {}
    def _norm(self,a): return float(sum(np.sum(x.astype(np.float64)**2) for x in a))
    def _loss(self,p,a): return 0.0
\end{lstlisting}
\smallskip
\begin{minipage}{\textwidth}
\small
FedCDA caches recent models of each client on the server and, after a warmup phase with plain FedAvg, aggregates the cached models that minimize an objective made of a loss term and a divergence term.
The placement is valid, since the cache and the selection live in the strategy on the server, but four checklist items of the algorithm are not fully correct.
\begin{itemize}
  \item \textit{Loss term.} The clients upload their loss and the server stores it (line 7), but \texttt{\_loss} returns 0 (line 26), so the objective in line 18 keeps only the divergence term.
  \item \textit{Warmup.} The selection runs from the first round (lines 9--20), and no branch performs the warmup phase with FedAvg.
  \item \textit{Batches.} The participants are split into batches by a fixed round-robin order (line 10), while the checklist asks for a random split.
\end{itemize}
\end{minipage}
\end{listing*}

\end{document}